\pdfoutput=1
\documentclass{article}

\PassOptionsToPackage{numbers,sort&compress}{natbib}
\usepackage[eandd,final]{neurips_2026}

\usepackage[utf8]{inputenc}%
\usepackage[T1]{fontenc}%
\usepackage{hyperref}
\usepackage{hyperref}
\hypersetup{
    colorlinks=true,
    linkcolor=blue,
    citecolor=blue,
    urlcolor=blue,
}

\usepackage{url}%
\usepackage{booktabs}%
\usepackage{amsfonts}%
\usepackage{nicefrac}%
\usepackage{microtype}%
\usepackage{xcolor}%

\usepackage{graphicx}
\usepackage{amsmath} 
\usepackage{amssymb} 
\usepackage{multirow}
\usepackage{amsthm}
\usepackage{algorithm}
\usepackage{algpseudocode}
\usepackage{caption}

\newtheorem{proposition}{Proposition}

\usepackage{tikz}
\usetikzlibrary{positioning, arrows.meta, decorations.pathreplacing, calc}

\usepackage[table]{xcolor}
\usepackage{wrapfig}
\usepackage{amssymb}
\usepackage{placeins}
\usepackage{pifont}

\title{What Downstream Scores Miss in Point-Cloud Self-Supervised Learning}

\author{%
  \textbf{Kohsuke Ide}$^{1,2}$ \quad \textbf{Ryousuke Yamada}$^{1,3}$ \quad \textbf{Yue Qiu}$^{1}$ \quad \textbf{Yoshihiro Fukuhara}$^{1,4}$ \\
  \textbf{Hirokatsu Kataoka}$^{1,5}$ \quad \textbf{Yuki M. Asano}$^{3}$ \quad \textbf{Yutaka Satoh}$^{1,2}$ \\[0.5em]
  $^{1}$National Institute of Advanced Industrial Science and Technology (AIST) \\
  $^{2}$University of Tsukuba \\
  $^{3}$Fundamental AI Lab, University of Technology Nuremberg \quad $^{4}$CADDi \\
  $^{5}$Visual Geometry Group (VGG), University of Oxford \\[0.3em]
  \url{https://kohsukeide.github.io/projects/what-scores-miss/}
}

\begin{document}

\maketitle

\begin{abstract}

Downstream scores are the standard evidence for progress in point-cloud self-supervised learning (SSL). But a score is not a mechanism: it does not explain why a representation improves. We ask three simple questions about the evaluation pipeline: what signal is learned, what geometry is visible, and what the score measures. These questions test whether a gain comes from the pretext objective, from the geometric support available in the input, or from the downstream readout itself.
Applied to cross-modal alignment, autoregressive prediction, and masked autoencoding, our diagnostics reveal that downstream scores often fail to identify the source of a gain. For Concerto, coordinate-only signals explain 28.9\% of the pretext-loss response but recover only 6.9\% of the downstream gain on ScanNet, separating pretext-loss explanation from representation transfer. For masked autoencoding, removing spatially coherent regions hurts much more than removing the same number of random points, showing that the visible geometry, not just the retained fraction, drives the score. For PointGPT, relaxing mask and order assumptions lowers downstream scores by at most 2.78 points on ScanObjectNN and 0.22 points on ShapeNetPart, showing that high scores can persist after weakening the intended autoregressive mechanism. These findings caution against treating downstream gains as self-evident representation progress in point-cloud SSL. We propose a diagnostic protocol that asks not only whether a score improves, but why it improves.

\end{abstract}

\section{Introduction}
\label{sec:intro}

Downstream scores are the standard evidence for progress in point-cloud
self-supervised learning (SSL)~\citep{xie2020pointcontrast,yu2022pointbert,
pang2022pointmae,zhang2022pointm2ae,chen2023pointgpt,zhang2024pcpmae,
zhang2025concerto,wu2025sonata,zhang2026utonia}.
A high score establishes benchmark performance, but it does not identify the
mechanism that produced a gain~\citep{damour2022underspecification,
teney2020goodhart}.
The same downstream improvement can arise from the intended pretext
dependency, from shortcut features that bypass it~\citep{geirhos2020shortcut,
robinson2021shortcut,zhang2024pcpmae}, from retained input
support that the task does not need~\citep{qi2017pointnet,ren2022benchmarking,
sun2022benchmarking}, or from how the reported score was
formed~\citep{alain2017understanding,hewitt2019designing,teney2020goodhart,
dwork2015adaptive,blum2015ladder}.
A diagnostic protocol is needed to distinguish these sources.

\begin{figure}[!t]
  \centering
  \includegraphics[width=0.98\linewidth]{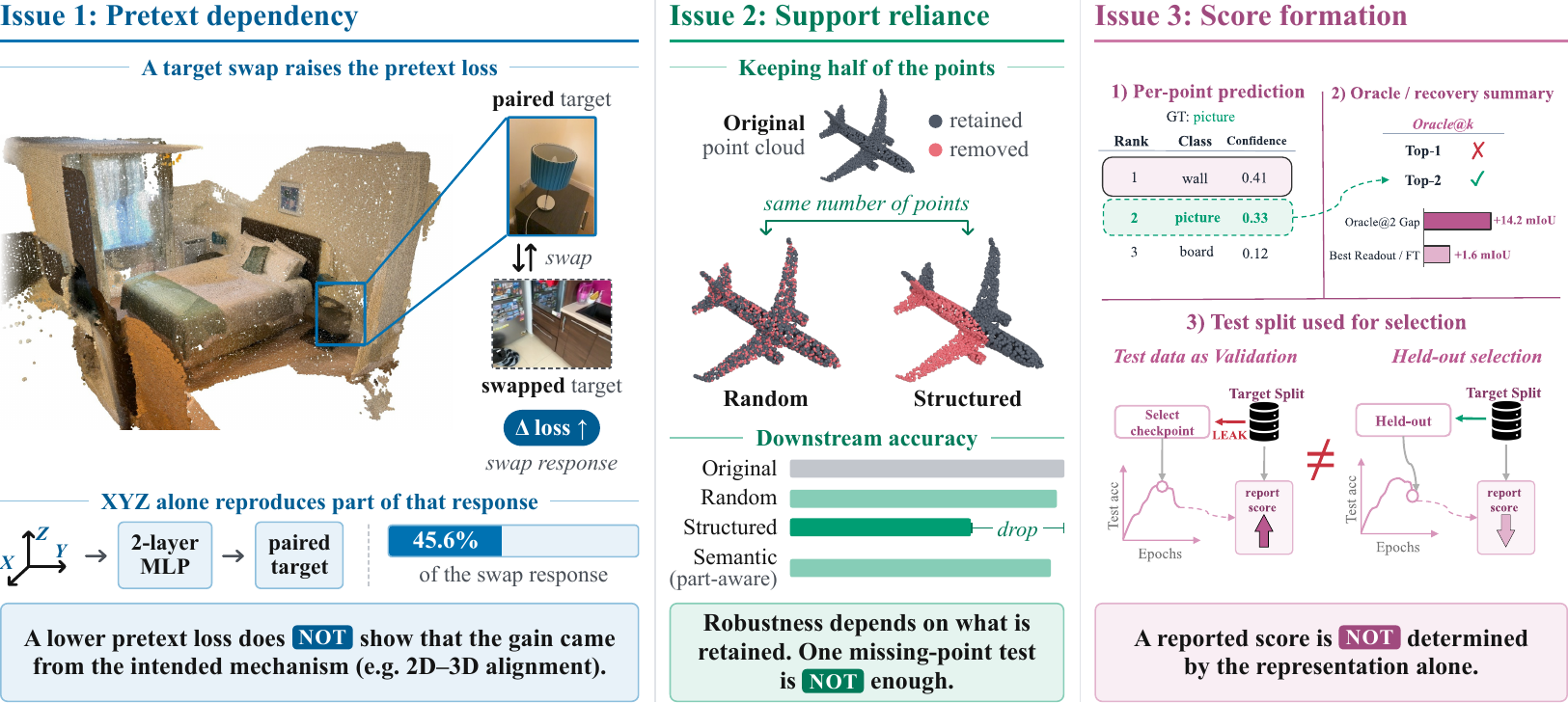}
  \vspace{-0.1em}
  \caption{\textbf{Three stages where a downstream score can be 
  underspecified: the pretext objective, retained input support, and 
  reported score.}
  Each stage has a standard score and an alternative explanation that 
  requires a controlled test. 
  The figure is schematic; tests and results are in 
  Section~\ref{sec:experiments}.}
  \label{fig:evidence_path}
  \vspace{-0.3em}
\end{figure}

We organize the diagnostics around three stages of the evaluation pipeline,
shown in Figure~\ref{fig:evidence_path}.
\textbf{Issue~1} asks whether the intended pretext dependency was needed: in
point-cloud SSL, coordinates, patch centers, and token order can reduce a
pretext loss without using the intended dependency~\citep{chen2023pointgpt,
zhang2024pcpmae,geirhos2020shortcut,robinson2021shortcut}.
\textbf{Issue~2} asks whether robustness to missing points reflects
task-relevant geometric support or redundant retained support: random point
removal can leave enough local, spatial, or semantic support for the task to
remain solvable~\citep{qi2017pointnet,qi2017pointnetpp,ren2022benchmarking,
sun2022benchmarking}.
\textbf{Issue~3} asks whether a reported score depends only on the
representation, or also on candidate sets, class-pair errors, post-hoc readout
checks, and checkpoint selection~\citep{alain2017understanding,
hewitt2019designing,teney2020goodhart,dwork2015adaptive,blum2015ladder}.
Section~\ref{sec:eval_setup} gives a minimal formal case for each stage, and
Section~\ref{sec:issues} states the three issues.

We test these issues across three common point-cloud SSL objective families:
cross-modal alignment~\citep{afham2022crosspoint,zhang2025concerto},
autoregressive prediction~\citep{chen2023pointgpt}, and masked
autoencoding~\citep{yu2022pointbert,pang2022pointmae,zhang2022pointm2ae,
zhang2024pcpmae}.
The families are not compared with each other; each has a different
side channel that can be tested against the intended dependency.
Concerto~\citep{zhang2025concerto} and PointGPT~\citep{chen2023pointgpt}
provide the pretext-side case studies.
Sonata~\citep{wu2025sonata}, Utonia~\citep{zhang2026utonia}, and
PTv3~\citep{wu2024ptv3} are additional scene-level models, including a
supervised reference.
Point-MAE~\citep{pang2022pointmae} and PCP-MAE~\citep{zhang2024pcpmae} extend
support and reported-score tests to masked autoencoders; for the
masked-autoencoding pretext-side issue, PCP-MAE provides prior evidence that
patch centers can act as a side channel.

The diagnostics show ambiguity at all three stages.
For Concerto, a coordinate-only control reproduces a coordinate-predictable
component of the cross-modal target-swap loss response (mean closure
\(28.9\%\) across six indoor datasets), but continued pretraining with a
coordinate-MLP target recovers only \(6.9\%\) of the cross-modal contribution to
ScanNet\citep{dai2017scannet} linear-probe mIoU.
Pretext-loss attribution and downstream representation attribution therefore
do not coincide, and a downstream score alone cannot reveal this difference.
For PointGPT, mask/order relaxations preserve high transfer with limited and
split-dependent downstream drops, which is itself an instance of score
underspecification: relaxed variants stay close to the reference score even though
the intended pretext mechanism is altered.
Under matched retained fractions, Structured50 produces much larger
downstream drops than Random50, and reported scores can depend on
candidate-set, class-pair, post-hoc readout, and checkpoint-selection effects.

Our position is methodological.
As point-cloud SSL scales toward larger backbones and stronger cross-modal
supervision, evaluation should distinguish representation progress from
improvements due to side channels, retained input support, or reporting
protocols.
The diagnostic protocol in Section~\ref{sec:discussion} specifies what
evidence we recommend when downstream gains are used as
claims of representation progress.
Our contributions are summarized as follows:
\begin{itemize}
    \setlength{\itemsep}{0pt}
    \setlength{\topsep}{2pt}
    \setlength{\parsep}{0pt}
    \setlength{\partopsep}{0pt}
    \item \textbf{A three-stage account of score underspecification in
    point-cloud SSL.}
    We separate ambiguity at the pretext objective, retained input support,
    and reported score, with formal examples for each stage.
    \item \textbf{Pretext-side diagnostics for cross-modal and autoregressive
    objectives.}
    A coordinate-only control explains part of Concerto's pretext-loss 
    response, but continued pretraining with a coordinate-MLP target recovers little of 
    the cross-modal contribution, so the loss-level effect does not carry over to the representation.
    PointGPT mask/order relaxations preserve high transfer with small, 
    split-dependent drops.
    Prior PCP-MAE evidence connects the same concern to masked autoencoding 
    via patch centers.
    \item \textbf{Evaluation-side diagnostics and reporting recommendations.}
    We show that random point removal alone is a weak support test, and that
    reported scores can hide candidate-set, class-pair, post-hoc readout, 
    and checkpoint-selection effects, motivating our reporting 
    recommendations.
\end{itemize}
\section{Formal Cases for the Three Stages}
\label{sec:eval_setup}
\vspace{-0.8em}

This section gives a minimal formal case for each stage. In each case, two
models that the standard report cannot separate are separated by a controlled
change.

\vspace{-0.8em}
\subsection{Pretext objective}
\label{subsec:formal_pretext}
\vspace{-0.8em}
Standard pretext and downstream risks can be identical for a representation
supported by the intended dependency and a representation supported by a
side-channel factor~\citep{damour2022underspecification,teney2020goodhart}.

Let \(\ell_y\) and \(\ell_u\) be fixed downstream and pretext losses with
readout classes \(\mathcal{H}_y\) and \(\mathcal{H}_u\); these are held fixed
across all distributions below.

For any distribution \(Q\) over \((x,y,u)\), define the optimal downstream and
pretext risks
\begin{equation}
R_y^Q(r) =
\inf_{h_y\in\mathcal{H}_y}
\mathbb{E}_{Q}\!\left[\ell_y(h_y(r(x)),y)\right],
\qquad
R_u^Q(r) =
\inf_{h_u\in\mathcal{H}_u}
\mathbb{E}_{Q}\!\left[\ell_u(h_u(r(x)),u)\right].
\end{equation}
We assume that the risks compared below are finite.
The \emph{standard report} of \(r\) under \(Q\) is
\begin{equation}
\mathrm{Obs}_Q(r) = \bigl(R_y^Q(r), R_u^Q(r)\bigr).
\end{equation}
In particular, \(\mathrm{Obs}_P(r)\) summarizes what standard pretext and
downstream evaluation observe about the representation under the standard data
distribution \(P\).

For pretext objectives, we distinguish a measurable \emph{target factor}
\(t:\mathcal{X}\to\mathcal{T}\) from a measurable \emph{side-channel factor}
\(q:\mathcal{X}\to\mathcal{Q}\).
The target factor carries the information that the intended pretext dependency
is meant to use.
The side-channel factor is predictive under \(P\) but can support the pretext
objective without using that intended dependency~\citep{geirhos2020shortcut,
robinson2021shortcut,scimeca2022shortcut}.
Whether a factor is target-relevant or a side channel is context-dependent:
a coordinate, density, or neighborhood cue may be central to one task and a
side channel in another.
Prior work on views, augmentations, and dataset biases makes the same general
point that learned invariances depend on the training design and data
distribution~\citep{tian2020views,purushwalkam2020demystifying,
xiao2021should,vonkugelgen2021self}.
In point clouds, such factors are explicit: coordinates, patch centers,
sampling density, local neighborhoods, the scene coordinate frame, and token
order can often be isolated, perturbed, or removed.
For shorthand, \((t,y)\), \((t,u)\), and \((q,y)\) denote
\((t(x),y)\), \((t(x),u)\), and \((q(x),y)\), respectively.

\begin{proposition}[Pretext-side observational non-identifiability]
\label{prop:nonidentifiability}
Let \(r_t(x)=\psi_t(t(x))\) be a target-supported representation and let
\(r_q(x)=\psi_q(q(x))\) be a side-channel-supported representation, where
\(\psi_t:\mathcal{T}\to\mathcal{Z}\) and
\(\psi_q:\mathcal{Q}\to\mathcal{Z}\) are measurable maps into the representation
space.
Assume that the same losses and readout classes defined above are used for all
risks below, and that the risks are finite.
If
\[
    \mathrm{Obs}_P(r_t)=\mathrm{Obs}_P(r_q),
\]
then any decision rule whose input is only \(\mathrm{Obs}_P(r)\) assigns the
same output to \(r_t\) and \(r_q\).
Thus, no evaluation that observes only \(\mathrm{Obs}_P\) can distinguish
whether the representation is target-supported or side-channel-supported.

Moreover, suppose there exists an intervention distribution
\(P^{\mathrm{int}}\) over \((x,y,u)\) that preserves the joint laws of
\((t(x),y)\) and \((t(x),u)\), while either
\[
    R_y^{P^{\mathrm{int}}}(r_q) \neq R_y^{P^{\mathrm{int}}}(r_t)
    \quad \text{or} \quad
    R_u^{P^{\mathrm{int}}}(r_q) \neq R_u^{P^{\mathrm{int}}}(r_t).
\]
Then
\[
    \mathrm{Obs}_{P^{\mathrm{int}}}(r_t) \neq
    \mathrm{Obs}_{P^{\mathrm{int}}}(r_q),
\]
and the two representations are distinguishable under the intervention.
\end{proposition}

The proof is in Appendix~\ref{app:proofs}.
The proposition is an existence result: it identifies representation pairs
equivalent under the standard report but separable under an appropriate
intervention.
The pretext-side tests in Section~\ref{subsec:diagnostics} make this
comparison at two levels: an objective-level coordinate-only control and
representation-level continued pretraining with a coordinate-MLP target;
Section~\ref{subsec:results_qa} reports a case where the two levels differ
in magnitude.

\vspace{-0.8em}
\subsection{Retained input support}
\label{subsec:formal_support}
\vspace{-0.8em}
A support test evaluates a trained predictor on a subset of the input points.
Consider an input with \(N\) points containing a spatially coherent,
task-relevant region \(S\) of \(r\) points, \(1\leq r<N\). A retention rule
keeps \(k\) points, \(1\leq k\leq N-r\), so the retained fraction is
\(\rho=k/N\). Random retention keeps a uniformly random \(k\)-subset, and a
structured retention keeps a \(k\)-subset chosen by a spatial rule. Let
\(E(f)\) be the probability that \(f\) misclassifies the input when only the
retained points are given.

\begin{proposition}[Random and structured retention]
\label{prop:random_support}
Let \(f_S\) be correct exactly when at least one point of \(S\) is retained,
and let \(f_R\) be correct on every retained subset, so both are correct on the
full input. Under random retention,
\[
E_{\mathrm{rand}}(f_S)-E_{\mathrm{rand}}(f_R)
=\binom{N-r}{k}\Big/\binom{N}{k}\leq(1-\rho)^{r}.
\]
Under a structured retention that keeps \(k\) points outside \(S\),
\(E_{\mathrm{struct}}(f_S)-E_{\mathrm{struct}}(f_R)=1\).
\end{proposition}
The proof is in Appendix~\ref{app:proofs}. The bound decays exponentially in
\(r\). When task-relevant information is repeated across many points, clean and
random-retention evaluations barely separate the two predictors, whereas a
structured retention at the same fraction separates them completely. The
support tests in Section~\ref{subsec:diagnostics} make this comparison at a
matched retained fraction.

\vspace{-0.8em}
\subsection{Reported score}
\label{subsec:formal_score}
\vspace{-0.8em}
Consider \(n\) evaluated elements, examples or points, with labels in
\(K\geq 3\) classes. A score function ranks the classes for each element
without ties, and its top-1 prediction is the first class. A top-1 report is
any quantity computed from the pairs of top-1 predictions and labels, such as
accuracy, the confusion matrix, per-class IoU, or mIoU. Oracle@2 accuracy is
the fraction of elements whose label is among the first two classes.

\begin{proposition}[Top-1 reports and candidate sets]
\label{prop:top1_candidates}
If two score functions have identical top-1 predictions on every element,
every top-1 report is identical for them. Their Oracle@2 accuracies can still
differ by as much as the top-1 error rate, the largest possible difference.
\end{proposition}
The proof and an mIoU example are in Appendix~\ref{app:proofs}. A top-1 report therefore cannot
distinguish errors whose correct class is ranked just below the prediction from
errors whose correct class is far from it. The reported-score tests in
Section~\ref{subsec:diagnostics} measure this difference with Oracle@\(k\).
\vspace{-0.8em}
\section{Three Issues in Interpreting Point-Cloud SSL Evaluation}
\label{sec:issues}
\vspace{-0.8em}

Section~\ref{sec:eval_setup} gave a minimal formal case for each stage.
This section extends each case to the corresponding issue in point-cloud SSL
evaluation, giving three issues that span the full evaluation pipeline:
the pretext objective, the retained input support, and the reported score.
Issue~1 is specific to SSL pretraining.
Issues~2 and~3 apply to evaluation more generally, but they are particularly
important for SSL because downstream transfer is the standard evidence for
representation progress~\citep{pang2022pointmae,chen2023pointgpt,
zhang2025concerto,wu2025sonata}.
Section~\ref{subsec:diagnostics} defines the controlled tests used to evaluate
these issues.

\vspace{-0.8em}
\subsection{Issue 1: A low pretext loss does not imply the intended dependency}
\label{subsec:issue_pretext}
\vspace{-0.8em}
A pretext objective is designed to make the representation rely on a specific
dependency.
Cross-modal alignment relies on paired image--point information, as in
CrossPoint~\citep{afham2022crosspoint} and Concerto~\citep{zhang2025concerto};
autoregressive point prediction relies on masking and a causal patch order, as in 
PointGPT~\citep{chen2023pointgpt}; and masked
autoencoding relies on visible point context to predict masked content, as in
Point-BERT~\citep{yu2022pointbert}, Point-MAE~\citep{pang2022pointmae}, and
Point-M2AE~\citep{zhang2022pointm2ae}.
Prior evidence from PCP-MAE~\citep{zhang2024pcpmae} shows that masked patch
centers can also act as a side channel.
A low pretext loss alone does not show that the intended dependency was used.
In point clouds, coordinates, patch centers, local density, the scene
coordinate frame, and token order can provide shortcuts for reducing
a pretext loss~\citep{geirhos2020shortcut,robinson2021shortcut,
scimeca2022shortcut,zhang2024pcpmae}.
A controlled test can expose a side-channel component in the pretext
objective, or show that downstream transfer alone does not require the
intended dependency.

\vspace{-0.8em}
\subsection{Issue 2: Missing-point robustness may not reflect 
task-relevant geometric support}
\label{subsec:issue_support}
\vspace{-0.8em}

Robustness to missing points is often read as evidence that a representation
uses stable 3D structure.
This inference does not follow automatically: a support test removes some
points from the input of a trained model and evaluates whether the task
remains solvable on the remaining points. This differs from standard
full-input evaluation and from pretraining-time masking, which determines what
the model must predict during learning.
Point-cloud inputs often contain redundant local, spatial, or semantic
information across nearby points.
LiDAR, RGB-D scans, and reconstructed scenes lose points through viewpoint,
occlusion, sensor range, sensor trajectory, or reconstruction artifacts,
rather than through independent random deletion~\citep{dai2017scannet,
baruch2021arkitscenes,yeshwanth2023scannetpp}.
Point-cloud robustness work has also shown that results depend strongly on
the type and severity of corruption~\citep{qi2017pointnet,qi2017pointnetpp,
ren2022benchmarking,sun2022benchmarking,levi2023epic}.
Random missing-point robustness alone is not evidence that a representation
relies on task-relevant geometric support; it must be compared with structured
or semantic support changes under a matched retained fraction.

\vspace{-0.8em}
\subsection{Issue 3: A reported score can leave the underlying mechanism 
unresolved}
\label{subsec:issue_readout}
\vspace{-0.8em}

A reported top-1 accuracy or mIoU does not depend only on the representation.
The same aggregate score can be affected by the representation, the
segmentation head or classifier used for evaluation, high-error class pairs,
and the checkpoint selection protocol.
The correct class may already be present among the top-\(k\) predictions even
when the top-1 prediction is wrong.
In 3D scene benchmarks, the label itself can also be wrong. ScanNet labels are
assigned by crowd workers to segments of an over-segmented
mesh~\citep{dai2017scannet}, its validation set has been fully relabeled
to correct noisy labels~\citep{ye2021noisy}, and automatic relabeling has been
reported to match or exceed the original label quality~\citep{weder2024labelmaker}.
A top-1 error alone does not show whether the representation, the readout, or
the label is at fault.
Feature probes, segmentation heads, and post-hoc readouts can therefore
expose different information about the same
representation~\citep{alain2017understanding,hewitt2019designing,
izmailov2022feature}.
Separately, once a benchmark split is used for checkpoint selection,
hyperparameter tuning, or early stopping, it is no longer an independent
final test set~\citep{teney2020goodhart,dwork2015adaptive,blum2015ladder}.
A reported score can depend on candidate-set headroom, class-pair errors,
post-hoc readout effects, and checkpoint selection.
\definecolor{darkgreen}{rgb}{0.0, 0.5, 0.0}
\newcommand{\gcheck}{\textcolor{darkgreen}{\checkmark}}

\begin{table}[!t]
    \centering
    \scriptsize
    \caption{\textbf{Models and diagnostic roles.}
    Columns indicate which issue each model contributes evidence to: pretext-side
    tests, support tests, and reported-score tests.
    Scene rows use candidate-set, class-pair, and post-hoc readout checks for
    Issue~3; object rows use checkpoint-selection checks.
    PTv3 is a supervised reference.
    A \(\checkmark^\ast\) marks prior literature evidence rather than a new
    pretext-side intervention in this paper.}
    \label{tab:model_roles}
    \setlength{\tabcolsep}{4pt}
    \renewcommand{\arraystretch}{1.05}
    \begin{tabular}{l l l c c c}
        \toprule
        Model & Scale & Pretext family & Pretext (Issue 1) & Support (Issue 2) & Reported score (Issue 3) \\
        \midrule
        Concerto~\citep{zhang2025concerto}    & Scene  & cross-modal              & \gcheck         & \gcheck & \gcheck \\
        Sonata~\citep{wu2025sonata}           & Scene  & self-distillation        & --              & \gcheck & \gcheck \\
        Utonia~\citep{zhang2026utonia}        & Scene  & cross-domain unified     & --              & \gcheck & \gcheck \\
        PointGPT~\citep{chen2023pointgpt}     & Object & autoregressive           & \gcheck         & \gcheck & \gcheck \\
        Point-MAE~\citep{pang2022pointmae}    & Object & masked AE                & --              & \gcheck & \gcheck \\
        PCP-MAE~\citep{zhang2024pcpmae}       & Object & center-aware masked AE   & \gcheck$^{*}$   & \gcheck & \gcheck \\
        \midrule
        PTv3~\citep{wu2024ptv3}                & Scene  & supervised               & --              & \gcheck & \gcheck \\
        \bottomrule
    \end{tabular}
\end{table}

\vspace{-0.8em}
\section{Experiments}
\label{sec:experiments}
\vspace{-0.8em}

\subsection{Setup}
\label{subsec:experiment_setup}

We test the three issues in Section~\ref{sec:issues} with controlled
comparisons. Each test varies one factor (the pretext target, the retained
input support, or the readout or checkpoint selection) while keeping the rest
of the evaluation protocol fixed.
Models are selected by their diagnostic role rather than for benchmark
comparison.
Table~\ref{tab:model_roles} summarizes the roles.
Sonata checkpoint provenance is reported in Appendix~\ref{app:checkpoint_details},
following recent concerns about downstream-scene inclusion during 3D SSL
pretraining~\citep{yamada2026lam3c}.

\noindent\textbf{Models.}
Concerto~\citep{zhang2025concerto} and PointGPT~\citep{chen2023pointgpt} are
the pretext-side case studies.
Concerto is a scene-level cross-modal point-cloud SSL method that aligns
point features with image-derived feature targets.
PointGPT adapts autoregressive patch prediction to point clouds, using
masking and a causal patch order.
Sonata~\citep{wu2025sonata} and Utonia~\citep{zhang2026utonia} are
scene-level SSL reference models, and PTv3~\citep{wu2024ptv3} is a 
supervised reference; together with Point-MAE~\citep{pang2022pointmae}
and PCP-MAE~\citep{zhang2024pcpmae} as object-level masked autoencoders,
they are used in the support and reported-score tests.
For the masked-autoencoding pretext-side issue, we rely on prior PCP-MAE 
evidence that masked patch centers can act as a side channel.
We use the smallest available model size unless otherwise noted. 
PointGPT relaxed variants are trained locally and reported separately. 
Additional details are in Appendix~\ref{app:checkpoint_details}.

\noindent\textbf{Datasets and tasks.}
Scene-level tests use ScanNet~\citep{dai2017scannet} segmentation.
The Concerto pretext-side tests use six indoor 
datasets~\citep{baruch2021arkitscenes,dai2017scannet,yeshwanth2023scannetpp,
armeni2016s3dis,ramakrishnan2021hm3d,zheng2020structured3d}.
Object-level tests use ScanObjectNN~\citep{uy2019scanobjectnn} classification
across the \texttt{obj\_bg}, \texttt{obj\_only}, and \texttt{PB\_T50\_RS}
variants, and ShapeNetPart~\citep{yi2016scalable} part segmentation.

\begin{figure}[!tbp]
    \centering
    \includegraphics[width=0.97\linewidth]{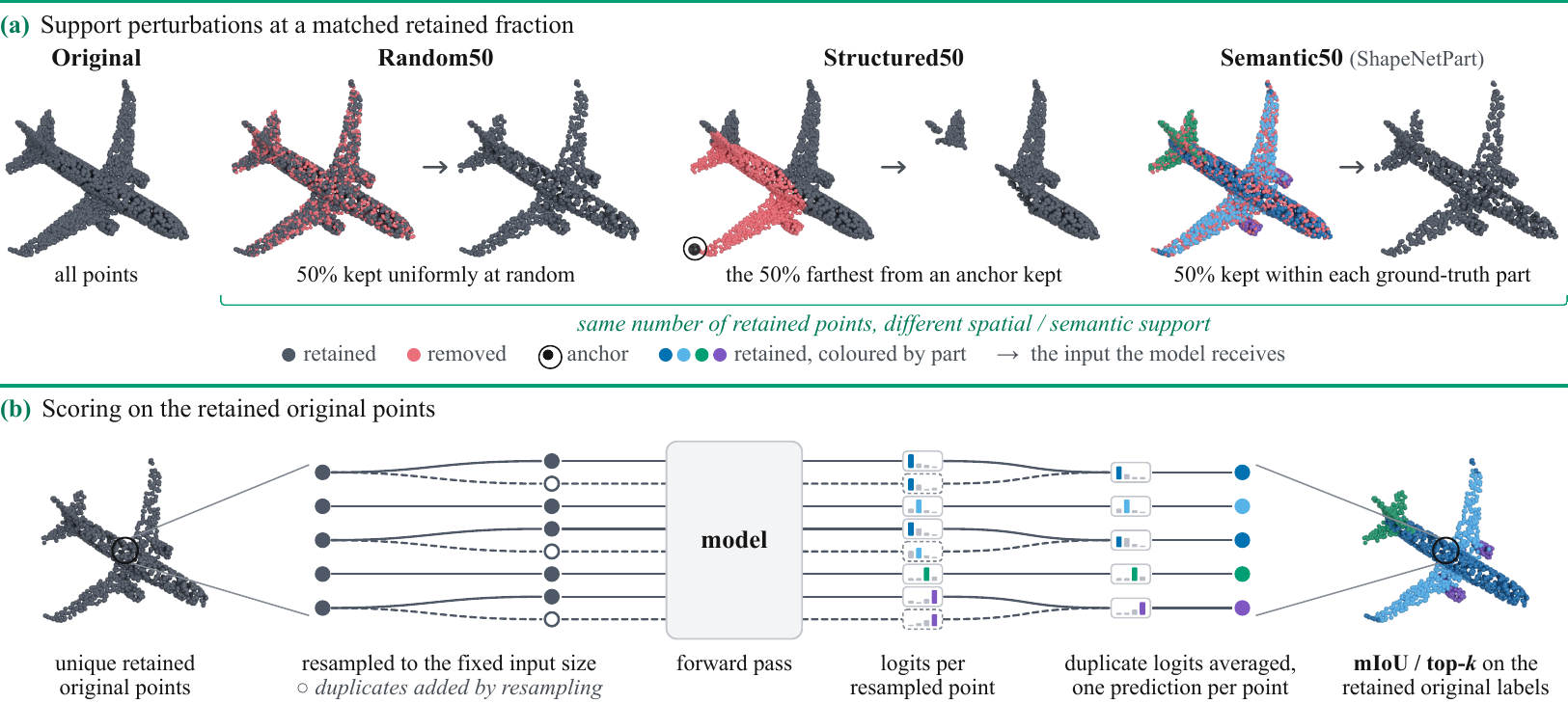}
    \caption{\textbf{Support perturbations for Issue~2.}
    (a) All conditions use a matched retained fraction but retain different points.
    Random\(R\) keeps \(R\%\) uniformly at random; Structured\(R\) changes
    spatial support; Semantic\(R\), used on ShapeNetPart, keeps \(R\%\) within
    each ground-truth part.
    (b) For part segmentation, scores are computed on unique retained original points;
    duplicate logits from fixed-size resampling are averaged back before scoring.}
    \label{fig:support_perturbation_schematic}
\end{figure}

\vspace{-0.8em}
\subsection{Diagnostics}
\label{subsec:diagnostics}
\vspace{-0.8em}

The tests below evaluate the three issues in Section~\ref{sec:issues}.
The pretext-side tests follow the comparison in
Proposition~\ref{prop:nonidentifiability}; support and reported-score tests
apply the same controlled-comparison approach at later stages.

\noindent\textbf{Pretext-side tests (Issue~1).}
For Concerto, we replace the paired image-derived target with a mismatched
target from another point, image, or scene (target swap), and we fit a coordinate-only control
that predicts the same target features from globally pooled XYZ coordinates.
The control receives no image features.
We report the relative pretext-loss increase under the target swap, and the
coordinate-only closure, defined as the fraction of this increase that the
coordinate-only control reproduces.
The coordinate-only closure measures coordinate predictability at the
pretext-target level, and does not by itself show that the downstream
representation also relies on coordinates.
To test whether this objective-level effect carries over to the downstream
representation, we run a representation-level test. We continue
pretraining the official Concerto backbone with the image-derived target
replaced by the coordinate-MLP prediction from the closure control, keeping
all other settings fixed.
We then evaluate ScanNet linear-probe mIoU and compare three rows: the
original cross-modal continuation, the coordinate-MLP continuation, and a
no-image-encoder continuation that removes image features entirely.
The no-image-encoder row is the downstream baseline: it bounds the
cross-modal contribution that the coordinate-MLP target could recover.
For PointGPT~\citep{chen2023pointgpt}, we compare the mask-on, causal-order
reference with three trained variants: one removes the dual mask, one
randomizes the patch order, and one does both.
We report the within-run pretext-loss decrease from the first to the final
checkpoint, and the downstream score of each variant relative to the
mask-on, causal-order reference.
For masked autoencoding, we rely on prior evidence from
PCP-MAE~\citep{zhang2024pcpmae} that masked patch centers can act as a
side channel.

\noindent\textbf{Support tests (Issue~2).}
We test which retained input support is sufficient for the downstream task.
The trained model and readout are fixed; we vary only the input support at
evaluation time.
Figure~\ref{fig:support_perturbation_schematic} illustrates the support
conditions, the matched-retained-fraction principle, and the retained-point
scoring procedure.
All support conditions are indexed by a retained fraction \(R\).
\textit{Random}\(R\) keeps \(R\%\) of points uniformly at random.
\textit{Structured}\(R\) changes spatial support under the same retained
fraction: for scene data, it retains whole spatial cells; for object data,
it uses a random anchor and keeps the farthest \(R\%\) of points from that
anchor.
\textit{Semantic}\(R\) applies to ShapeNetPart and keeps \(R\%\) of points
within each ground-truth part~\citep{yi2016scalable}.
For part segmentation, mIoU is computed on unique retained original points;
if retained points are resampled to match a fixed input size, duplicate
logits are averaged back to each retained point before scoring.
For scene segmentation, we state the scoring target explicitly: 
retained-support scores are computed on the retained points only, while 
full-scene propagation assigns labels to the entire scene from the 
predictions on retained points.
Additional support-test details and grouping controls are provided in Appendices~\ref{app:support_details} and~\ref{app:grouping_controls}.

\noindent\textbf{Reported-score tests (Issue~3).}
We test whether a reported downstream score is determined only by the
representation, or also by how predictions are read out and which checkpoint
is reported.
These tests do not change the task or the input support; only the readout or
the checkpoint selection changes.
For ScanNet segmentation~\citep{dai2017scannet}, Oracle@\(k\) replaces the 
top-1 prediction with the ground-truth class when that class appears among the 
top-\(k\) predictions.
Oracle@\(k\) measures candidate-set headroom and is not a prediction method.
For high-error class pairs, we report three metrics on each pair: the
observed target-to-confusion error rate, segmentation-head balanced 
accuracy, and feature-probe balanced
accuracy~\citep{alain2017understanding,hewitt2019designing}.
Post-hoc readout checks then test whether the candidate-set headroom can be
recovered by class-prior correction~\citep{kang2020decoupling,ren2020balanced},
prototype/kNN readout~\citep{snell2017prototypical,wu2018instance}, or 
constrained top-\(k\) reranking, while the representation is held fixed.
For ScanObjectNN~\citep{uy2019scanobjectnn}, we compare the standard
protocol, which selects the checkpoint on the test split, with held-out
checkpoint selection~\citep{teney2020goodhart,dwork2015adaptive,blum2015ladder}.
This tests whether object-level reported accuracy depends on the
checkpoint selection, not only on the learned representation.

\begin{figure}[!t]
    \centering
    \includegraphics[width=0.92\linewidth]{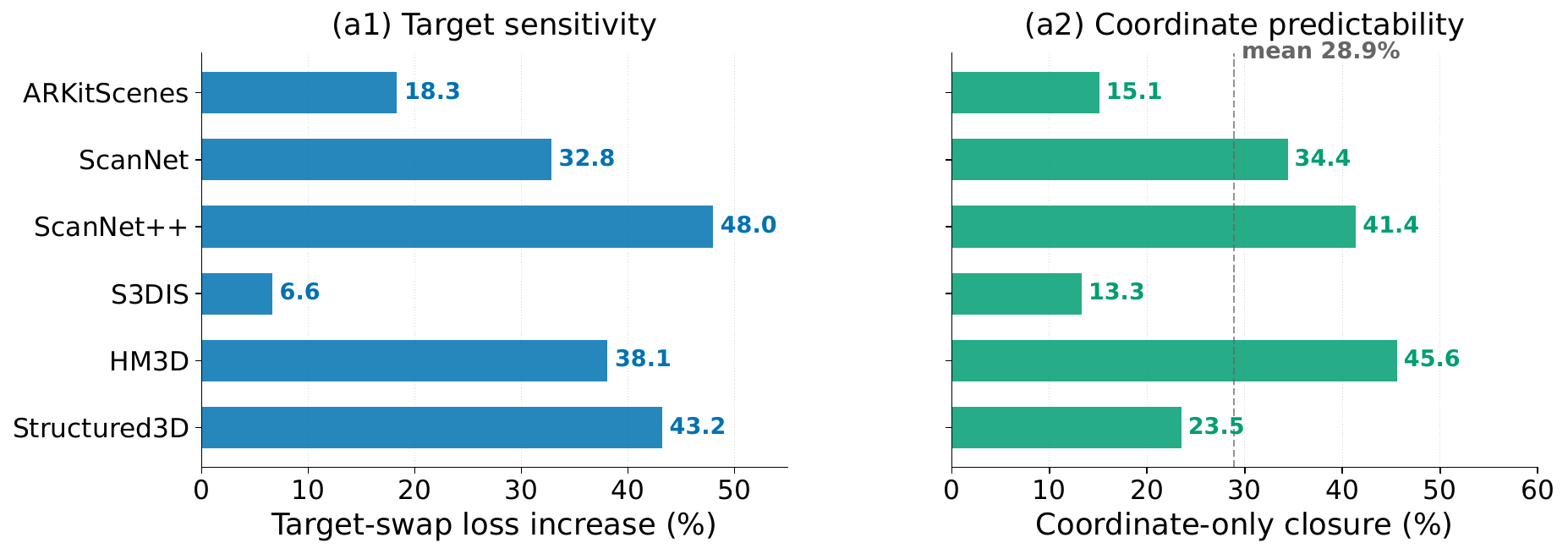}
    \caption{\textbf{Concerto pretext-dependency diagnostics.}
    Target-swap response and coordinate-only closure across six indoor
    datasets.
    Target swap reports the maximum raw target-swap loss increase normalized by
    the clean pretext loss, \(100\times \max_s \Delta L_s/L_{\mathrm{clean}}\),
    when the paired image-derived target is replaced by a mismatched target while
    the 3D input is fixed.
    Coordinate-only closure measures the fraction of the mean target-swap response reproduced
    by a control that predicts the same target features from pooled
    coordinates (x,y,z values) only.}
    \label{fig:q1_concerto}
    \vspace{-8pt}
\end{figure}

\begin{table}[t]
\centering
\scriptsize
\caption{\textbf{PointGPT mask/order relaxations on object downstream tasks.}
Pretext loss \(\downarrow\) is the within-run relative loss decrease from
the first to the final checkpoint, in percent. ScanObjectNN reports top-1
accuracy across the \texttt{obj\_bg}, \texttt{obj\_only}, and 
\texttt{PB\_T50\_RS} variants; ShapeNetPart reports instance mIoU. The 
mask-on, causal-order row is the reference; the largest downstream drop 
across the relaxed variants is \(2.78\) percentage points on ScanObjectNN 
and \(0.22\) points on ShapeNetPart.}
\label{tab:q1_pointgpt}
\setlength{\tabcolsep}{4pt}
\renewcommand{\arraystretch}{1.05}
\resizebox{0.9\linewidth}{!}{%
\begin{tabular}{llrrrrr}
\toprule
 & & & \multicolumn{3}{c}{ScanObjectNN (top-1)} & ShapeNetPart \\
\cmidrule(lr){4-6}\cmidrule(lr){7-7}
Mask & Order & Pretext loss \(\downarrow\) (\%) &
\texttt{obj\_bg} & \texttt{obj\_only} & \texttt{PB\_T50\_RS} &
Inst. mIoU \\
\midrule
on  & causal     & --    & 90.36 & 90.53 & 86.68 & 85.66 \\
off & causal     & 90.66 & 89.21 & 89.38 & 84.19 & 85.60 \\
off & randomized & 89.02 & 90.53 & 88.30 & 83.97 & 85.55 \\
on  & randomized & 88.72 & 90.02 & 87.95 & 83.90 & 85.44 \\
\bottomrule
\end{tabular}}
\vspace{-2pt}
\end{table}

\vspace{-0.8em}
\subsection{Results and QA}
\label{subsec:results_qa}
\vspace{-0.8em}
We organize the results by the three issues in Section~\ref{sec:issues},
following the same path as Figure~\ref{fig:evidence_path}: the pretext
objective, retained input support, and reported score.
For each stage, we ask what a downstream score leaves unresolved.

\vspace{0.5em}
\noindent\underline{\textbf{Q1 / Issue 1:}}
\textbf{Was the intended pretext dependency necessary?}

\noindent\underline{\textbf{A:}}
A low pretext loss or a high downstream score does not show that the
intended dependency was used; the pretext objective and the downstream
representation can disagree about the role of a side-channel factor
~\citep{geirhos2020shortcut,robinson2021shortcut,damour2022underspecification}.
For Concerto~\citep{zhang2025concerto}, target swaps show that the 
cross-modal objective is sensitive to paired image-derived targets; 
coordinate-only controls reproduce a dataset-dependent part of that loss 
response, but a representation-level test recovers only a small 
share of the cross-modal downstream gap.
For PointGPT~\citep{chen2023pointgpt}, mask/order relaxations give limited 
and split-dependent downstream drops despite large pretext-loss decreases.

\begin{wraptable}{r}{0.42\linewidth}
\centering
\footnotesize
\vspace{-0.9em}
\caption{\textbf{Concerto representation-level test on ScanNet linear 
probing.} 
The coordinate-MLP target retains \(84.8\%\) of Concerto's absolute mIoU 
but recovers only \(\mathbf{6.9\%}\) of the cross-modal gap. 
Gap recovery is computed against the no-image-encoder baseline.}
\label{tab:q1_concerto_continuation}
\setlength{\tabcolsep}{4pt}
\renewcommand{\arraystretch}{1.05}
\begin{tabular}{lrr}
\toprule
Continuation target     & mIoU  & Gap recovery \\
\midrule
Cross-modal (Concerto)  & 47.94 & 100\% \\
Coordinate-MLP          & 40.64 & \textbf{6.9\%} \\
No image encoder        & 40.10 & 0\% (ref.) \\
\bottomrule
\end{tabular}
\vspace{-1.5em}
\end{wraptable}

Figure~\ref{fig:q1_concerto} reports objective-level diagnostics across six
indoor datasets: target-swap loss increases and the corresponding 
coordinate-only closure, with mean closure \(28.9\%\) and range
\(13.3\%\)--\(45.6\%\).

Table~\ref{tab:q1_pointgpt} reports the PointGPT mask/order relaxations.
We compare the mask-on, causal-order reference with three variants that 
relax masking, the patch order, or both.
Each relaxed variant reduces its own pretext loss by at least \(88.7\%\) 
from the first to the final checkpoint, so they are trained variants rather
than unoptimized baselines.
Their downstream changes are small and split-dependent.
On ScanObjectNN~\citep{uy2019scanobjectnn} \texttt{obj\_bg}, the relaxed
rows lie within \(-1.15\) to \(+0.17\) points of the mask-on, causal-order
reference.
On the more challenging ScanObjectNN \texttt{obj\_only} and 
\texttt{PB\_T50\_RS} variants, the largest drop across all three relaxed 
variants is \(2.78\) percentage points (pp), and on ShapeNetPart
~\citep{yi2016scalable} the largest instance-mIoU change is \(0.22\) points.
This is itself an instance of score underspecification: the relaxed variants
stay close to the reference downstream score even though the intended pretext
mechanism is altered.
For masked autoencoding, prior evidence from PCP-MAE~\citep{zhang2024pcpmae}
shows that masked patch centers can act as a side channel.

\vspace{0.5em}
\noindent\underline{\textbf{Q2 / Issue 2:}}
\textbf{Does missing-point robustness reflect task-relevant geometric support?}

\begin{figure}[!t]
    \centering
    \includegraphics[width=\linewidth]{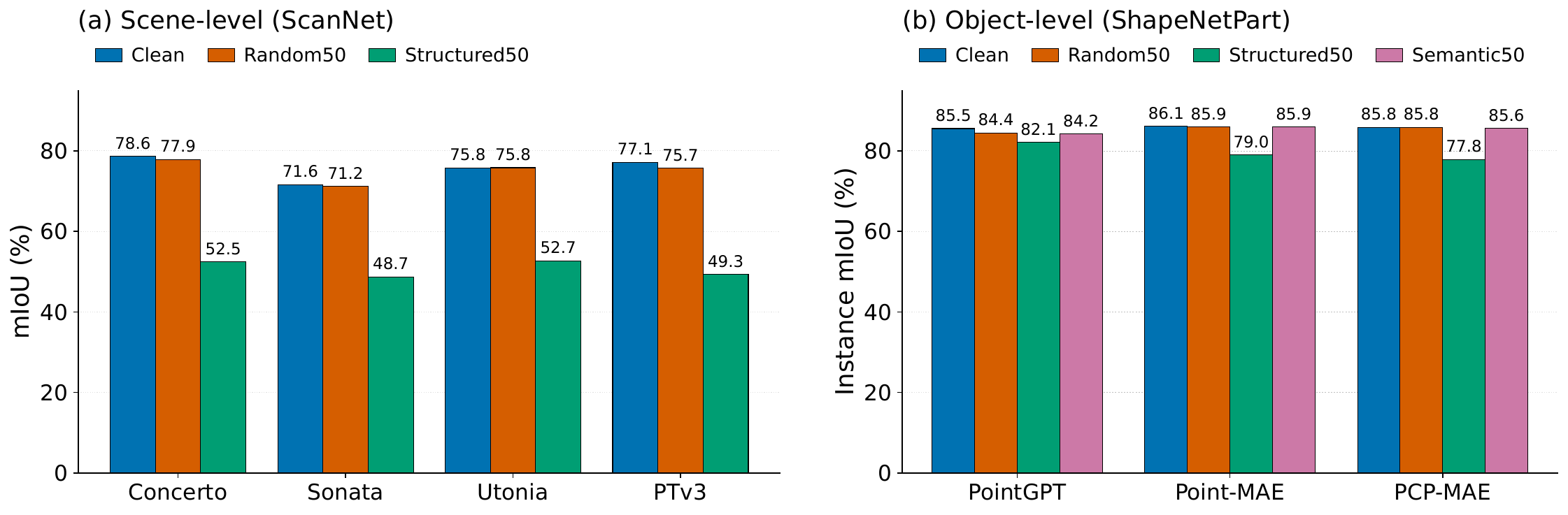}
    \caption{\textbf{Support tests.}
    (a) ScanNet segmentation under mIoU.
    (b) ShapeNetPart part segmentation under instance mIoU on unique retained
    original points.
    All bars use matched retained fraction \(R=50\).
    Retained-fraction curves and null-reference definitions are in
    Appendix~\ref{app:support_details}; grouping controls are in
    Appendix~\ref{app:grouping_controls}.}
    \vspace{-0.3em}
    \label{fig:q2_support_reliance}
\end{figure}

\noindent\underline{\textbf{A:}}
Not by itself.
Random point removal can leave enough local, spatial, or semantic information
for the task to remain solvable~\citep{qi2017pointnet,qi2017pointnetpp,
ren2022benchmarking,sun2022benchmarking}.
We therefore compare Random50 with Structured50, and on ShapeNetPart also
with Semantic50, under matched retained fractions; these conditions are
defined in Section~\ref{subsec:diagnostics}.
Figure~\ref{fig:q2_support_reliance} uses a \(50\%\) retained fraction;
retained-fraction curves at \(R \in \{80, 50, 20, 10\}\) are in
Appendix~\ref{app:support_details}.

Figure~\ref{fig:q2_support_reliance}(a) shows the scene-level pattern on
ScanNet~\citep{dai2017scannet} under full-scene propagation from retained 
support.
Random50 stays close to the clean score across all four scene models.
In contrast, Structured50 produces a much larger drop under the same
retained fraction: Concerto changes from \(78.64\) mIoU on clean input to
\(77.89\) under Random50, but to \(52.45\) under Structured50.
The same qualitative pattern appears for Sonata~\citep{wu2025sonata}, 
Utonia~\citep{zhang2026utonia}, and supervised PTv3~\citep{wu2024ptv3}.
The support condition can affect model selection. PTv3 scores
\(77.1\) mIoU on clean inputs versus \(75.8\) for Utonia,
while Structured50 gives \(49.3\) for PTv3 and \(52.7\) for Utonia.
This comparison does not isolate the effect of SSL pretraining, but it shows
that the model ranking can depend on the available geometric support.

Figure~\ref{fig:q2_support_reliance}(b) shows the object-level pattern on
ShapeNetPart~\citep{yi2016scalable}.
For Point-MAE~\citep{pang2022pointmae} and PCP-MAE~\citep{zhang2024pcpmae},
Random50 is almost identical to clean
(\(85.93\) and \(85.82\) instance mIoU vs.\ clean \(86.08\) and \(85.83\)),
and Semantic50 is also close to clean (\(85.91\) and \(85.61\)); 
Structured50 instead drops to \(78.95\) and \(77.81\).
Semantic50 keeps \(50\%\) of points within each part, but Structured50 can
also change part composition, and this comparison does not separate that
change from the spatial-support change.
PointGPT is more sensitive to random support removal, but the same ordering
holds: Structured50 (\(82.12\)) is lower than Random50 (\(84.42\)), and
Semantic50 (\(84.20\)) sits close to Random50.
Random missing-point robustness is therefore a weak diagnostic by itself; it
should be compared with structured and semantic support changes before it is
used as evidence for task-relevant geometric support.

\FloatBarrier
\vspace{0.5em}
\noindent\underline{\textbf{Q3 / Issue 3:}}
\textbf{What does a reported score leave unresolved?}

\noindent\underline{\textbf{A:}}
A reported score does not depend only on the representation
~\citep{damour2022underspecification,teney2020goodhart}.
At scene scale, top-1 mIoU leaves candidate-set headroom, class-pair errors,
and post-hoc readout effects unresolved.
At object scale, ScanObjectNN accuracy changes under different
checkpoint-selection protocols.

\begin{figure}[!htbp]
    \centering
    \includegraphics[width=\linewidth]{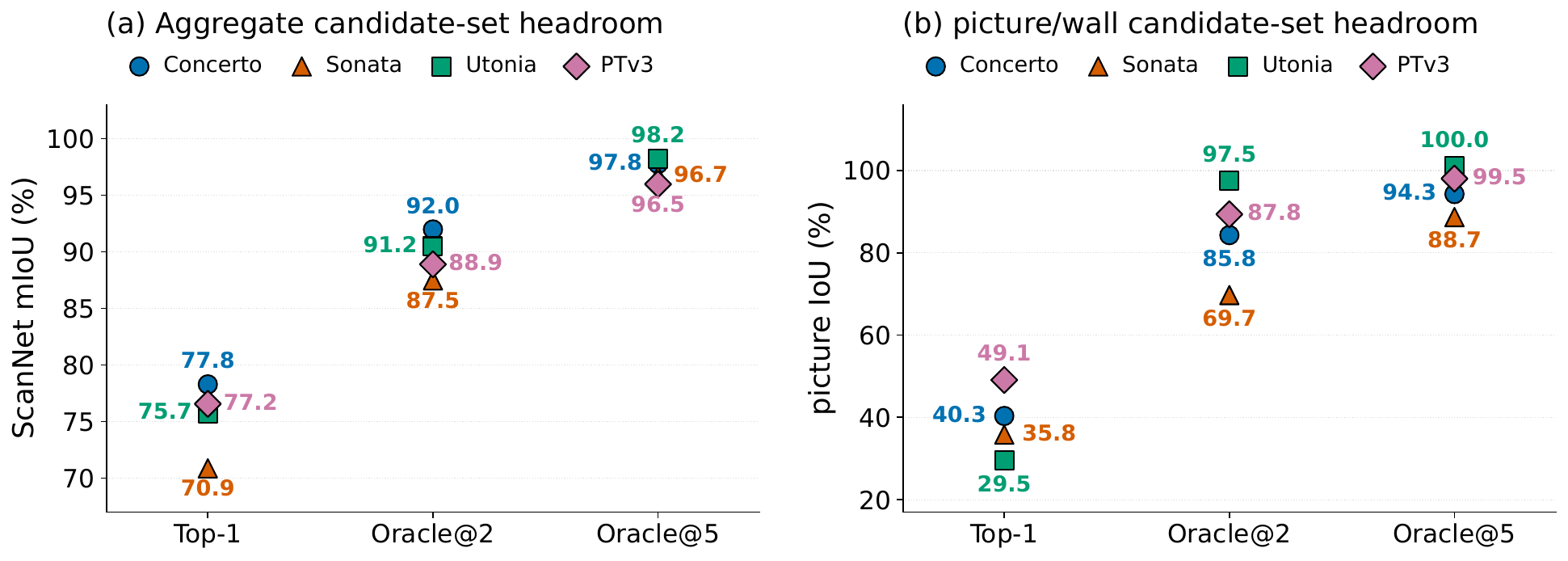}
    \caption{\textbf{Reported-score tests on ScanNet.}
    (a) Aggregate candidate-set headroom.
    (b) Candidate-set headroom for the \texttt{picture}/\texttt{wall} pair.
    Oracle@\(k\) uses the ground-truth class only when it is already in the
    top-\(k\) predictions; it is a diagnostic, not a prediction
    method.
    Tables~\ref{tab:q3_pair_diagnostics}--\ref{tab:q3_reporting_protocol}
    report class-pair, post-hoc readout, and checkpoint-selection checks.}
    \label{fig:q3_reported_score}
    \vspace{-0.3em}
\end{figure}

Figure~\ref{fig:q3_reported_score}(a) shows aggregate candidate-set headroom
on ScanNet.
Oracle@2 and Oracle@5 substantially increase mIoU for Concerto, Sonata,
Utonia, and supervised PTv3.
Oracle@\(k\) uses the ground-truth class only when that class is already in
the top-\(k\) predictions; Oracle@\(k\) measures candidate-set headroom and
is not a prediction method.
Figure~\ref{fig:q3_reported_score}(b) shows the same effect for the
\texttt{picture}/\texttt{wall} class pair.

\begin{table}[!tbp]
\centering
\scriptsize

\begin{minipage}[t]{0.58\linewidth}
\centering
\captionof{table}{\textbf{Class-pair diagnostics on ScanNet.}
FP-BA and Head-BA are pairwise balanced accuracy on frozen point features and
on the segmentation-head decision.
Target\(\to\)conf. is the top-1 error rate from target to confusion class.
All values are percentages; PTv3 is supervised.}
\label{tab:q3_pair_diagnostics}
\vspace{0.3em}
\setlength{\tabcolsep}{2.5pt}
\renewcommand{\arraystretch}{0.98}
\resizebox{\linewidth}{!}{%
\begin{tabular}{llccc}
\toprule
Pair & Model & FP-BA & Head-BA & Target\(\to\)conf. \\
\midrule
\multirow{4}{*}{picture\(\to\)wall}
 & Concerto  & 70.4 & 69.9 & 43.8 \\
 & Sonata    & 75.0 & 64.5 & 47.8 \\
 & Utonia    & 88.5 & 93.2 & 12.8 \\
 & PTv3      & 96.3 & 88.9 & 23.3 \\
\midrule
\multirow{4}{*}{door\(\to\)wall}
 & Concerto  & 86.6 & 95.2 &  6.8 \\
 & Sonata    & 92.1 & 93.0 & 11.5 \\
 & Utonia    & 72.9 & 96.2 &  5.9 \\
 & PTv3      & 93.6 & 93.9 & 10.0 \\
\midrule
\multirow{4}{*}{counter\(\to\)cabinet}
 & Concerto  & 92.8 & 93.1 &  9.5 \\
 & Sonata    & 94.9 & 94.5 &  8.7 \\
 & Utonia    & 67.4 & 95.0 &  5.2 \\
 & PTv3      & 95.8 & 97.1 &  2.2 \\
\bottomrule
\end{tabular}}
\end{minipage}
\hfill
\begin{minipage}[t]{0.39\linewidth}
\centering

\captionof{table}{\textbf{Post-hoc readout checks on ScanNet.}
mIoU (\%). Best post-hoc is the best fixed-representation readout among the
families defined in Section~\ref{subsec:diagnostics}.}
~\label{tab:q3_readout_checks}
\vspace{-0.1em}
\setlength{\tabcolsep}{3pt}
\renewcommand{\arraystretch}{0.98}
\resizebox{\linewidth}{!}{%
\begin{tabular}{lccc}
\toprule
Model    & Top-1 & Oracle@2 & Best post-hoc \\
\midrule
Concerto & 77.8 & 92.0 & 77.8 \\
Sonata   & 70.9 & 87.5 & 71.0 \\
Utonia   & 75.7 & 91.2 & 75.7 \\
PTv3     & 77.2 & 88.9 & 77.3 \\
\bottomrule
\end{tabular}}

\vspace{0.6em}

\captionof{table}{\textbf{Checkpoint selection on ScanObjectNN.}
Top-1 accuracy (\%). Std. is the standard protocol, which selects the checkpoint on the test
split; H.O. is a separate run that selects on a held-out training split.}
\label{tab:q3_reporting_protocol}
\vspace{-1em}
\setlength{\tabcolsep}{2pt}
\renewcommand{\arraystretch}{0.98}
\resizebox{\linewidth}{!}{%
\begin{tabular}{lcccccc}
\toprule
 & \multicolumn{2}{c}{\texttt{obj\_bg}}
 & \multicolumn{2}{c}{\texttt{obj\_only}}
 & \multicolumn{2}{c}{\texttt{PB\_T50\_RS}} \\
\cmidrule(lr){2-3}\cmidrule(lr){4-5}\cmidrule(lr){6-7}
Model     & Std. & H.O. & Std. & H.O. & Std. & H.O. \\
\midrule
PointGPT  & 90.0 & 89.9 & 91.2 & 87.3 & 86.1 & 85.7 \\
Point-MAE & 89.3 & 85.9 & 86.8 & 86.4 & 84.8 & 83.1 \\
PCP-MAE   & 94.5 & 92.8 & 93.3 & 92.3 & 89.5 & 88.9 \\
\bottomrule
\end{tabular}}

\end{minipage}
\end{table}

Table~\ref{tab:q3_pair_diagnostics} reports three high-error class pairs.
Feature probes show that frozen point features often retain pairwise signal,
while the segmentation head and top-1 decision can still produce class-pair
errors; the pattern is strongest for \texttt{picture}$\to$\texttt{wall}.
PTv3 acts as a supervised reference: the issue is not unique to SSL, but its
severity differs by model and segmentation head.
Table~\ref{tab:q3_readout_checks} shows that fixed-representation post-hoc
readouts recover only a small fraction of the Oracle@\(k\) headroom.
Table~\ref{tab:q3_reporting_protocol} shows the effect of checkpoint
selection on ScanObjectNN: PointGPT on \texttt{obj\_only} changes from 
\(91.2\%\) to \(87.3\%\) under held-out checkpoint selection.
A reported score can therefore depend on candidate sets, class-pair 
errors, post-hoc readout checks, and checkpoint selection.
\vspace{-0.8em}
\section{Related Work}
\label{sec:related}
\vspace{-0.8em}

\noindent\textbf{Point-cloud SSL and score-based progress.}
Point-cloud SSL has scaled through stronger backbones, larger pretraining
data, and diverse objectives, including contrastive learning, masked
modeling, autoregressive prediction, cross-modal supervision, and
self-distillation~\citep{xie2020pointcontrast,afham2022crosspoint,
yu2022pointbert,pang2022pointmae,zhang2022pointm2ae,chen2023pointgpt,
zhang2024pcpmae,zhang2025concerto,wu2025sonata,zhang2026utonia}.
As downstream transfer becomes the main evidence for representation progress,
score interpretation becomes more important: a higher score shows benchmark
performance, but it does not identify which dependency, input support, or
reporting protocol produced the gain.

\noindent\textbf{Score interpretation beyond point clouds.}
On the training side, shortcut learning, view-and-augmentation studies, and
identifiability results show that high performance can rely on unintended
features and that learned invariances depend on training 
design~\citep{geirhos2020shortcut,robinson2021shortcut,
tian2020views,vonkugelgen2021self}.
On the evaluation side, point-cloud robustness, probe, and 
adaptive-evaluation analyses show that aggregate scores depend on 
perturbations, readouts, and split protocols~\citep{ren2022benchmarking,
sun2022benchmarking,alain2017understanding,hewitt2019designing,
teney2020goodhart,dwork2015adaptive,blum2015ladder}.
These concerns are well established, but they have not been jointly tested
for point-cloud SSL, where coordinates, patch centers, retained input
support, and token order can be perturbed directly.

\noindent\textbf{Mechanistic interpretability.}
Mechanistic interpretability studies how model behavior arises from internal
features, activations, or circuits~\citep{somvanshi2026bridging}. Our
diagnostics instead vary the pretext dependency, visible support, or readout
to test which part of the learning and evaluation setup affects a result.
The two approaches are complementary. Our tests can identify dependencies for
closer investigation, while mechanistic analyses can examine how those
dependencies are implemented inside the model.

\noindent\textbf{Provenance of reported 3D SSL scores.}
Recent work on video-generated point-cloud pretraining raises a related
data-provenance concern: standard 3D SSL pretraining data can include
validation or test scenes from downstream datasets, and removing these
scenes changes reported performance for current 3D SSL 
baselines~\citep{yamada2026lam3c}.
Our diagnostics complement this concern by testing the pretext objective,
retained input support, and reported score directly.
\vspace{-0.8em}
\section{Discussion and Limitations}
\label{sec:discussion}
\vspace{-0.8em}

As point-cloud SSL scales to larger backbones, larger data, and stronger objectives, downstream scores will remain the main evidence for representation progress. But scale also makes interpretation more fragile, because a higher score can reflect the intended pretext signal, the retained geometric support, or the downstream readout.
The relevant side channels are context-dependent. In indoor scene segmentation, an upright gravity frame is often implicit, and coordinates can predict classes such as \texttt{wall} and \texttt{floor}. In broader deployments, these same coordinate cues may not generalize. This connects point-cloud SSL to a broader underspecification problem, in which models with similar held-out performance can diverge in deployment~\citep{damour2022underspecification} and highly predictive features can fail under robustness checks~\citep{ilyas2019adversarial}.
Rotation sensitivity is a separate diagnostic that changes the coordinate frame without removing points, and its interpretation depends on the task (Appendix~\ref{app:support_details}).
Our diagnostics identify which stage a result depends on, and mechanistic analyses can then examine how that dependence is implemented inside the model.
We therefore argue for a more diagnostic standard for point-cloud SSL: a downstream gain should be treated not as a self-evident sign of representation progress, but as a claim whose mechanism must be tested.

Concretely, the evidence needed to interpret a downstream gain depends on the claim being made. The report should identify the intended pretext dependency and any side channels in the input that could explain the same signal. It should test the retained support beyond random removal, using matched retained fractions and at least one structured or semantic change to the visible geometry. It should report candidate-set headroom, such as Oracle@\(k\), together with post-hoc checks of the downstream readout. It should specify how checkpoints and splits were chosen, distinguishing held-out selection, official checkpoints, and selection on the test split. It should also document data provenance, including whether downstream train, validation, or test scenes appear in the pretraining data or in the checkpoint-selection pool. For each claim, the evidence can be reported as supported or not supported under the tested controls, unresolved, or not evaluated.

Several limitations should be noted. Our propositions give limited examples of ambiguity at each stage, and the support and reported-score experiments are empirical controls. Our model coverage is not exhaustive. We test cross-modal alignment and autoregressive prediction directly, relate masked autoencoding to prior PCP-MAE evidence, and leave contrastive point-cloud SSL for future work. Our benchmarks focus on indoor scenes and ShapeNet objects, so outdoor LiDAR and dynamic scenes may introduce different side channels. Finally, our structured-removal and post-hoc readout checks cover only a finite set of perturbations and readout families. Thus, the numerical conclusions depend on the checkpoints, datasets, retained fractions, and reporting protocols used here, and the diagnostics should be re-measured when applied to new models or domains, with interventions defined around the dependency or input support relevant to that setting.

\section*{Acknowledgments}
This work was conducted by AIST researchers under FRONTia, a Japanese national program led by the Ministry of Economy, Trade and Industry of Japan (METI) and the New Energy and Industrial Technology Development Organization (NEDO), aimed at developing a domestic multimodal foundation model for AI robots and physical AI. This work was supported by the AIST policy-based budget project ``R\&D on Generative AI Foundation Models for the Physical Domain''.

This work was supported by Japan Science and Technology Agency (JST) as part of Adopting Sustainable Partnerships for Innovative Research Ecosystem (ASPIRE), Grant Number JPMJAP2518. We used ABCI 3.0 provided by AIST and AIST Solutions with support from ``ABCI 3.0 Development Acceleration Use''.

This paper is based on results obtained from the BRIDGE Program (R7-H05), implemented by the Cabinet Office, Government of Japan.

\bibliographystyle{unsrtnat}
\bibliography{main}

\appendix

\section{Proofs of Propositions~\ref{prop:nonidentifiability}--\ref{prop:top1_candidates}}
\label{app:proofs}

We first prove Proposition~\ref{prop:nonidentifiability} under the notation of Section~\ref{subsec:formal_pretext}.
Let \(x\in\mathcal{X}\) denote an input, \(y\in\mathcal{Y}\) a downstream
label, and \(u\in\mathcal{U}\) a pretext target. Let
\(r:\mathcal{X}\to\mathcal{Z}\) be a representation and let
\[
    \mathrm{Obs}_P(r)=\bigl(R_y^P(r),R_u^P(r)\bigr)
\]
be the standard report, where
\[
    R_y^P(r)=\inf_{h_y\in\mathcal{H}_y}
    \mathbb{E}_{P}\!\left[\ell_y(h_y(r(x)),y)\right],
    \qquad
    R_u^P(r)=\inf_{h_u\in\mathcal{H}_u}
    \mathbb{E}_{P}\!\left[\ell_u(h_u(r(x)),u)\right].
\]
Here \(\mathcal{H}_y\) and \(\mathcal{H}_u\) are the downstream and pretext
readout classes. The proof assumes measurable maps, finite risks, and the same
readout classes when risks are compared under \(P\) and
\(P^{\mathrm{int}}\). Let \(t:\mathcal{X}\to\mathcal{T}\) be the target
factor and \(q:\mathcal{X}\to\mathcal{Q}\) the side-channel factor. The two
representations in the proposition are
\[
    r_t(x)=\psi_t(t(x)), \qquad r_q(x)=\psi_q(q(x)),
\]
with measurable maps \(\psi_t:\mathcal{T}\to\mathcal{Z}\) and
\(\psi_q:\mathcal{Q}\to\mathcal{Z}\).

\paragraph{Indistinguishability under \(P\).}
By assumption,
\[
    \mathrm{Obs}_{P}(r_t)=\mathrm{Obs}_{P}(r_q).
\]
Equivalently,
\[
    R_y^P(r_t)=R_y^P(r_q), \qquad R_u^P(r_t)=R_u^P(r_q).
\]
Any evaluation rule \(\delta\) that observes only the standard report therefore
receives the same input for \(r_t\) and \(r_q\):
\[
    \delta(\mathrm{Obs}_{P}(r_t))
    =
    \delta(\mathrm{Obs}_{P}(r_q)).
\]
Thus, an evaluation protocol that observes only \(\mathrm{Obs}_{P}\) cannot
distinguish whether the representation is target-supported or
side-channel-supported.

\paragraph{Distinguishability under \(P^{\mathrm{int}}\).}
Now suppose \(P^{\mathrm{int}}\) preserves the joint laws of \((t,y)\) and
\((t,u)\). Since \(r_t(x)=\psi_t(t(x))\), preservation of these joint laws also
preserves the induced joint laws of \((\psi_t(t),y)\) and
\((\psi_t(t),u)\). Therefore,
\begin{align}
    R_y^{P^{\mathrm{int}}}(r_t)
    &= \inf_{h_y\in\mathcal{H}_y}
    \mathbb{E}_{P^{\mathrm{int}}}
    \!\left[\ell_y(h_y(\psi_t(t)),y)\right] \nonumber \\
    &= \inf_{h_y\in\mathcal{H}_y}
    \mathbb{E}_{P}
    \!\left[\ell_y(h_y(\psi_t(t)),y)\right]
     = R_y^P(r_t),
    \\
    R_u^{P^{\mathrm{int}}}(r_t)
    &= \inf_{h_u\in\mathcal{H}_u}
    \mathbb{E}_{P^{\mathrm{int}}}
    \!\left[\ell_u(h_u(\psi_t(t)),u)\right] \nonumber \\
    &= \inf_{h_u\in\mathcal{H}_u}
    \mathbb{E}_{P}
    \!\left[\ell_u(h_u(\psi_t(t)),u)\right]
     = R_u^P(r_t).
\end{align}
The proposition further assumes that the intervention separates the
side-channel representation: at least one risk of \(r_q\) under
\(P^{\mathrm{int}}\) differs from the corresponding risk of \(r_t\):
\[
    R_y^{P^{\mathrm{int}}}(r_q)\neq R_y^{P^{\mathrm{int}}}(r_t)
    \quad\text{or}\quad
    R_u^{P^{\mathrm{int}}}(r_q)\neq R_u^{P^{\mathrm{int}}}(r_t).
\]
Hence,
\[
    \mathrm{Obs}_{P^{\mathrm{int}}}(r_t)
    \neq
    \mathrm{Obs}_{P^{\mathrm{int}}}(r_q).
\]
A risk-based statistic under \(P^{\mathrm{int}}\) can then distinguish the two
representations. For example, if the downstream risks differ, choose
\(\eta\) strictly between \(R_y^{P^{\mathrm{int}}}(r_t)\) and
\(R_y^{P^{\mathrm{int}}}(r_q)\), and define
\[
    \delta_y(r)=
    \mathbf{1}\!\left[
    R_y^{P^{\mathrm{int}}}(r)\le \eta
    \right].
\]
Then \(\delta_y(r_t)\neq\delta_y(r_q)\). The same construction applies to the
pretext risk if the pretext risks differ. Thus, the two representations are
equivalent under \(\mathrm{Obs}_{P}\) but distinguishable under
\(\mathrm{Obs}_{P^{\mathrm{int}}}\) whenever the intervention preserves the
target factor's joint laws and separates the side-channel representation.
\qed

\paragraph{Scope of the proposition.}
The proposition is an existence result. It does not claim that every
intervention separates every side-channel representation. It states that if two
representations are equivalent under the standard report and an intervention
preserves the target factor's joint laws while separating the side-channel
representation, then the
intervention can distinguish the two. The pretext-side diagnostics in
Section~\ref{subsec:diagnostics} follow this comparison for the Concerto
and PointGPT case studies.

\paragraph{A concrete pair for Proposition~\ref{prop:nonidentifiability}.}
Let \(x=(a,b)\in\{0,1\}^2\), \(t(x)=a\), \(q(x)=b\), and \(y=u=a\), with the
zero-one loss and all binary readouts. Under \(P\), \(a\) is a fair bit and
\(b=a\), so \(r_t=t\) and \(r_q=q\) both have zero downstream and pretext risk,
and \(\mathrm{Obs}_P(r_t)=\mathrm{Obs}_P(r_q)=(0,0)\). Under
\(P^{\mathrm{int}}\), \(a\) and \(b\) are independent fair bits and still
\(y=u=a\). The joint laws of \((t,y)\) and \((t,u)\) are unchanged, \(r_t\)
keeps the risks \((0,0)\), and \(r_q\) has the risks \((1/2,1/2)\). This pair
satisfies both parts of the proposition. It illustrates the statement and is
not a model of the data in our experiments.

\paragraph{Proof of Proposition~\ref{prop:random_support}.}
Both predictors are correct on the full input, which contains \(S\).
Under random retention, \(f_R\) is always correct, and \(f_S\) is incorrect
exactly when the retained subset misses \(S\). This happens for
\(\binom{N-r}{k}\) of the \(\binom{N}{k}\) equally likely subsets, which gives
the equality. For the bound,
\[
\binom{N-r}{k}\Big/\binom{N}{k}
=\binom{N-k}{r}\Big/\binom{N}{r}
=\prod_{j=0}^{r-1}\frac{N-k-j}{N-j},
\]
and each factor is at most \((N-k)/N=1-\rho\), because
\((N-k)(N-j)-N(N-k-j)=kj\geq 0\).
Since \(k\leq N-r\), a \(k\)-subset outside \(S\) exists. On it, \(f_S\) is
incorrect and \(f_R\) is correct. \qed

\paragraph{Scope of Proposition~\ref{prop:random_support}.}
\(E\) is an input-level zero-one error, not the retained-point segmentation
mIoU used in Section~\ref{sec:experiments}. The predictors \(f_S\) and \(f_R\)
are constructed to show that the two retention rules can disagree. The
proposition does not claim that a predictor like \(f_R\) exists for every
task, that every structured removal is harmful, or that structured retention
scores below random retention at every retained fraction
(Appendix~\ref{app:support_details}). With \(\rho=1/2\) and \(r=10\), for
example, the random-retention difference is at most \(2^{-10}\approx0.001\),
whereas the structured retention that excludes \(S\) gives a difference
of \(1\).

\paragraph{Proof of Proposition~\ref{prop:top1_candidates}.}
Every top-1 report is a function of the pairs of top-1 predictions and labels,
which are identical for the two score functions. Let \(e\) be the top-1 error
rate. An element whose top-1 prediction is correct counts toward Oracle@2
accuracy for both functions, so both Oracle@2 accuracies lie in \([1-e,1]\)
and differ by at most \(e\). To attain \(e\), on each misclassified element let
the first function rank the label second and the second function rank it
third, with another class second. Such a class exists because \(K\geq 3\). The
top-1 predictions are unchanged, and the two Oracle@2 accuracies are \(1\) and
\(1-e\). \qed

\paragraph{An mIoU example for Proposition~\ref{prop:top1_candidates}.}
The reported-score tests use Oracle@\(k\) mIoU, and the accuracy bound does not
carry over to mIoU. Take six elements with labels \((1,1,2,2,3,3)\) and the
common top-1 prediction \((1,2,2,3,3,1)\). Each class has one true positive,
one false positive, and one false negative, so both score functions have
accuracy \(1/2\) and mIoU \(1/3\). On the three misclassified elements, let the
first function rank the label second and the second function rank it third.
Oracle@2 corrects all three errors for the first function, giving mIoU \(1\),
and none for the second, which stays at \(1/3\). Identical top-1 reports
therefore leave Oracle@2 mIoU undetermined, and here the difference \(2/3\)
exceeds the top-1 error rate \(1/2\). The ranking is a joint output of the
representation and its readout, and Oracle@\(k\) is computed against the given
labels. A large Oracle@\(k\) gap therefore does not show that the
representation alone contains the answer, that a practical readout can recover
it, or that the labels are correct.

\FloatBarrier

\section{Pretext-side Details}
\label{app:pretext_details}

\paragraph{Concerto target-swap construction.}
We keep the point cloud and its predicted features fixed and replace only the
image-derived targets used in the pretext loss. Algorithm~\ref{alg:target_swap}
summarizes the target-swap procedure. For a target group $g$, $T_g$ denotes
the features belonging to that group.

\begin{algorithm}[htbp]
\caption{Target-swap diagnostic}
\label{alg:target_swap}
\begin{algorithmic}[1]
\Require Target features $T$ with image and scene indices, predictions $P$
\Require Swap mode $m \in \{\text{global}, \text{cross-image}, \text{cross-scene}\}$
\Ensure Pretext loss with swapped targets
\State $G \gets$ target groups by image or scene if $m$ is a group-swap mode,
       otherwise $G \gets \varnothing$
\If{$m = \text{global}$ or $|G| = 1$}
    \If{$|T| > 1$}
        \State $T' \gets$ a random permutation of $T$ without self-matches
    \Else
        \State $T' \gets T$
    \EndIf
\Else
    \State $\pi \gets$ a random permutation of $G$ without self-matches
    \For{each destination group $g \in G$}
        \State $S \gets T_{\pi(g)}$ \Comment{Features from the source group}
        \If{$|S| \neq |T_g|$}
            \State $T'_g \gets$ sample $|T_g|$ features from $S$ with replacement
        \Else
            \State $T'_g \gets S$
        \EndIf
    \EndFor
\EndIf
\State \Return pretext loss computed from $P$ and $T'$
\end{algorithmic}
\end{algorithm}

\paragraph{Concerto coordinate-only closure.}
For Concerto~\citep{zhang2025concerto}, the target-swap diagnostics replace
the paired image-derived target while keeping the 3D input fixed. Let
\(L_{\mathrm{clean}}\) be the clean pretext loss and
\(\Delta L_s=L_s-L_{\mathrm{clean}}\) the raw loss increase for swap type
\(s\). We use the global, cross-image, and cross-scene swap types reported in
Table~\ref{tab:app_concerto_pretext}. Let \(\bar{L}_{\mathrm{swap}}\) denote
the mean swapped-target loss over the swap types used for coordinate-only
calibration, and let \(L_{\mathrm{coord}}\) be the coordinate-only control
loss. We report
\[
    \mathrm{closure}
    =
    100\times
    \frac{\bar{L}_{\mathrm{swap}}-L_{\mathrm{coord}}}
         {\bar{L}_{\mathrm{swap}}-L_{\mathrm{clean}}}.
\]
Closure is an objective-level diagnostic. It measures a
coordinate-predictable component of the target-swap loss response; it is not a
measurement of the downstream contribution of coordinates. Figure~\ref{fig:q1_concerto}
reports target sensitivity as
\(100\times\max_s \Delta L_s/L_{\mathrm{clean}}\), and
Table~\ref{tab:app_concerto_pretext} reports the raw loss increases.

To examine variation across datasets, we measured the mean cosine distance
between paired and swapped targets in separate diagnostic runs
(Table~\ref{tab:app_target_distance}). Cross-scene swaps produced the largest
target distance on all six datasets, tied with cross-image swaps on
ARKitScenes, and the largest loss increase on five, with S3DIS as the
exception. Target distance ranges only from \(0.73\) to \(0.86\), whereas the
normalized loss increase ranges from \(6.6\%\) to \(48.0\%\). Requiring the
replacement image to come from the same scene lowers the distance by \(0.02\)
to \(0.05\), to \(0.75\)--\(0.82\). S3DIS has both the smallest distance and the
smallest response. The remaining variation may reflect target redundancy, scene
composition, or how predictable the targets are from
coordinates, and the six datasets do not identify a single cause. Target distance
alone does not explain the variation in loss response across datasets.

\begin{table}[!htbp]
\centering
\scriptsize
\caption{\textbf{Concerto target distance by swap type.}
Mean \(1-\cos(t,t')\) between paired and swapped targets over 32 batches per
dataset, at most 4096 rows per batch. Same-scene values come from a separate
run and are \(0.02\)--\(0.05\) below the unconstrained cross-image value of that
run. Distances and loss responses are dataset-level summaries, not paired
batches. The last column is the target sensitivity of
Figure~\ref{fig:q1_concerto}.}
\label{tab:app_target_distance}
\begin{tabular}{lccccc}
\toprule
Dataset & Global & Cross-image & Cross-scene & Same-scene & Loss increase (\%) \\
\midrule
ARKitScenes & 0.8046 & 0.8428 & 0.8428 & 0.8179 & 18.3 \\
ScanNet & 0.8310 & 0.8406 & 0.8534 & 0.8152 & 32.8 \\
ScanNet++ & 0.8096 & 0.8200 & 0.8340 & 0.7797 & 48.0 \\
S3DIS & 0.7346 & 0.8028 & 0.8193 & 0.7482 & 6.6 \\
HM3D & 0.8313 & 0.8501 & 0.8599 & 0.8128 & 38.1 \\
Structured3D & 0.7970 & 0.8153 & 0.8294 & 0.7669 & 43.2 \\
\bottomrule
\end{tabular}
\end{table}

\begin{table}[!htbp]
\centering
\scriptsize
\caption{\textbf{Concerto six-dataset pretext-side diagnostics.}
Clean is the unperturbed pretext loss. Swap columns report raw loss increases
\(\Delta L\) relative to the clean loss. The target-sensitivity panel in
Figure~\ref{fig:q1_concerto} normalizes the maximum \(\Delta L\) by the clean
loss. XYZ closure is the coordinate-only closure defined above. S3DIS values are
computed on a validation cache.}
\label{tab:app_concerto_pretext}
\setlength{\tabcolsep}{4pt}
\renewcommand{\arraystretch}{1.05}
\resizebox{\linewidth}{!}{%
\begin{tabular}{lrrrrrr}
\toprule
Dataset
& Clean loss
& Global swap \(\Delta L\)
& Cross-image \(\Delta L\)
& Cross-scene \(\Delta L\)
& Max \(\Delta L\)
& XYZ closure (\%) \\
\midrule
ARKitScenes  & 5.8340 & 0.9358 & 1.0420 & 1.0680 & 1.0680 & 15.1 \\
ScanNet      & 5.6468 & 1.6490 & 1.4724 & 1.8526 & 1.8526 & 34.4 \\
ScanNet++    & 5.0148 & 2.1901 & 2.1987 & 2.4061 & 2.4061 & 41.4 \\
S3DIS        & 5.8761 & 0.2972 & 0.3881 & 0.2157 & 0.3881 & 13.3 \\
HM3D         & 5.3425 & 1.7223 & 1.9208 & 2.0342 & 2.0342 & 45.6 \\
Structured3D & 4.9125 & 1.8330 & 1.8061 & 2.1224 & 2.1224 & 23.5 \\
\midrule
Mean / range & -- & -- & -- & -- & -- & 28.9 / 13.3--45.6 \\
\bottomrule
\end{tabular}}
\end{table}

\paragraph{Concerto serialization sensitivity.}
PTv3 forms attention windows from points ordered along space-filling
curves~\citep{wu2024ptv3}. We evaluated the Concerto checkpoint with a fixed
backbone and a linear ScanNet segmentation head under the conditions in
Table~\ref{tab:app_serialization}. This probe is separate from the
continuation experiment in Table~\ref{tab:q1_concerto_continuation}. The
standard serialization schemes differ by at most \(0.12\) points. The last two
conditions use the same permutation and random seed. One reorders points while
keeping their attention windows, and the other changes which points share a window.
They differ by \(0.42\) points, and all five conditions lie within \(0.83\)
points. The locality-preserving condition is itself \(0.29\) points below the
default, so we read the \(0.42\)-point difference as a small sensitivity under
this evaluation, not as an estimate of what mattered during pretraining. The
checkpoint does not include the pretraining head needed to evaluate the pretext
loss under the same intervention, so this test addresses downstream transfer
only.

\begin{table}[!htbp]
\centering
\scriptsize
\caption{\textbf{Concerto serialization conditions.} ScanNet linear-probe mIoU
(\%) with a fixed backbone.}
\label{tab:app_serialization}
\begin{tabular}{lc}
\toprule
Condition & mIoU \\
\midrule
Default (official serialization) & 77.71 \\
Z-order only & 77.78 \\
Hilbert only & 77.83 \\
Reordered, attention windows preserved & 77.42 \\
Reordered, attention windows changed & 77.00 \\
\bottomrule
\end{tabular}
\end{table}

\paragraph{PointGPT mask/order variants.}
We use the PointGPT-S size for the autoregressive case study
\citep{chen2023pointgpt}. Larger PointGPT variants use additional pretraining
stages and post-pretraining data, which are outside the scope of the matched
mask/order relaxations used here. The PointGPT-S reference and relaxed variants
share the same downstream protocol. PointGPT combines a causal attention mask
with a dual mask that additionally hides a random subset of preceding patches
from attention~\citep{chen2023pointgpt}. The no-mask variants set the dual-mask
ratio from \(0.7\) to \(0\) and keep the causal mask in the extractor and the
generator. The order-randomized variants serialize the patches in a random
order instead of the default spatial order, again under the causal mask, so
they change the spatial ordering of the sequence rather than remove
autoregression.

The relaxed PointGPT variants are trained runs rather than unoptimized
baselines. The first logged losses of the no-mask, no-mask + order-randomized,
and mask-on + order-randomized runs are all approximately \(356.9\), and their
final logged losses are \(33.36\), \(39.19\), and \(40.27\), respectively.
These endpoints correspond to within-run pretext-loss decreases of
\(90.66\%\), \(89.02\%\), and \(88.72\%\). The mask-on +
order-randomized results are reported with the other variants in
Table~\ref{tab:q1_pointgpt}.

\paragraph{Masked autoencoding.}
For masked autoencoding, the pretext-side evidence comes from PCP-MAE, which
shows that masked patch centers can act as a side channel in point masked
autoencoding~\citep{zhang2024pcpmae}. Point-MAE~\citep{pang2022pointmae} and
PCP-MAE are used in this paper for support and reported-score tests. We do not
introduce a new masked-autoencoding pretext intervention.

\FloatBarrier

\section{Support-Test Details}
\label{app:support_details}

\paragraph{Perturbation definitions.}
Random\(R\) keeps \(R\%\) of points uniformly at random. Structured\(R\)
changes spatial support under the same retained fraction. For scene data, it
retains whole spatial cells. For object data, it uses an anchor point and
keeps the farthest \(R\%\) of points from that anchor. Semantic\(R\) applies
to ShapeNetPart~\citep{yi2016scalable}: it keeps \(R\%\) of points within each
ground-truth part. Semantic\(R\) is therefore part-composition-preserving
thinning, not semantic-part removal.

\paragraph{Null-reference rows.}
Object-level xyz-zero rows keep the input size fixed while zeroing coordinate
geometry. Scene-level feature-zero rows keep the geometry but zero point
features. These rows are lower references for the support tests, not deployment
conditions.

\paragraph{Retained-point scoring.}
For ShapeNetPart, scores are computed on unique retained original points. When
a fixed-size forward pass requires resampling, duplicate logits are averaged
back to each retained original point before mIoU is computed. This prevents
resampling duplicates from changing the metric weight. As in the standard
ShapeNetPart evaluation, a valid part of the shape category that is absent from
both the prediction and the ground truth receives IoU \(1\). Because only
retained points are scored, Random\(R\) and Structured\(R\) change the scored
point set as well as the input.

\begin{figure}[!htbp]
    \centering
    \includegraphics[width=0.96\linewidth]{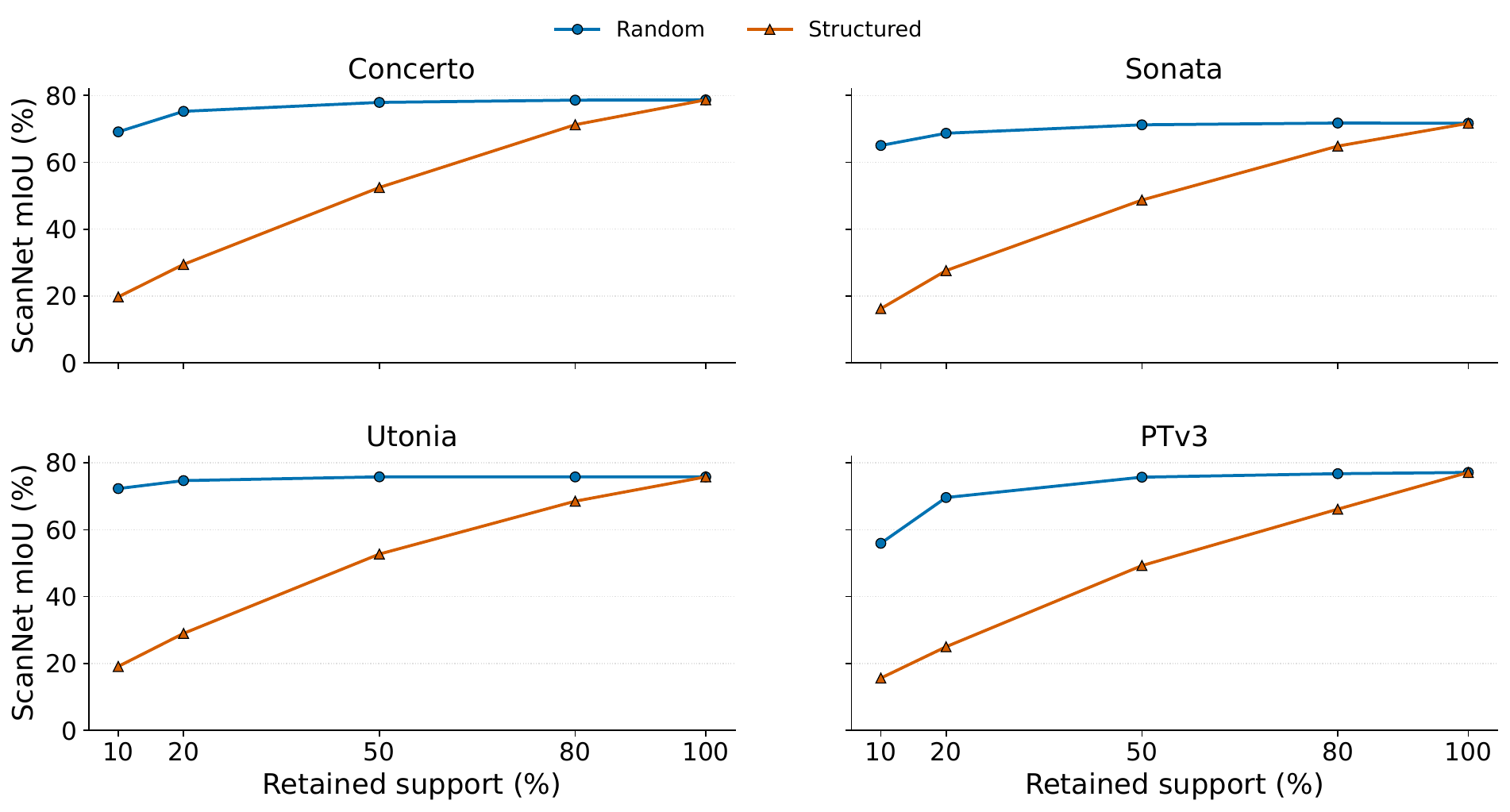}
    \caption{\textbf{Scene-level retained-fraction curves.}
    Random\(R\) and Structured\(R\) are evaluated at retained fractions
    \(R\in\{80,50,20,10\}\) with the model and readout fixed. The clean
    score is shown at \(R=100\). Scores are full-scene propagated ScanNet
    mIoU. These curves justify using \(R=50\) in the main figure as a
    conservative retained-support stress: random removal remains close to the
    clean score, while structured support changes already produce much larger
    drops.}
    \label{fig:app_scene_keep_curves}
\end{figure}

\begin{figure}[!htbp]
    \centering
    \includegraphics[width=0.96\linewidth]{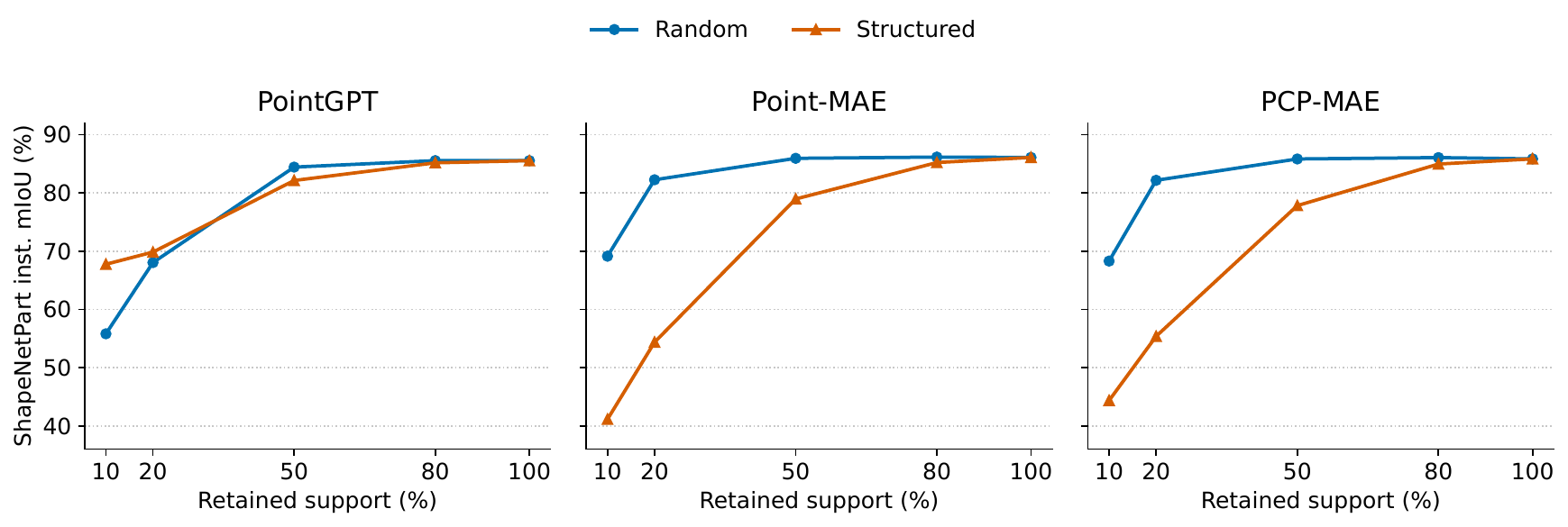}
    \caption{\textbf{Object-level retained-fraction curves on ShapeNetPart.}
    Scores are instance mIoU on unique retained original points. Random\(R\)
    keeps points uniformly at random, while Structured\(R\) changes spatial
    support. Semantic\(R\) closely tracks Random\(R\) and is reported separately
    in Table~\ref{tab:app_object_semantic_random} to avoid overplotting.}
    \label{fig:app_object_keep_curves}
\end{figure}

\paragraph{Retained-fraction curves.}
Figures~\ref{fig:app_scene_keep_curves} and~\ref{fig:app_object_keep_curves}
report retained-fraction curves behind the \(50\%\) support setting used in
the main text. The scene curves use full-scene propagated ScanNet mIoU. The
object curves use ShapeNetPart instance mIoU on unique retained original
points. For ShapeNetPart, Semantic\(R\) closely tracks Random\(R\); to keep
the figure legible, the curves show Random\(R\) and Structured\(R\), and
Table~\ref{tab:app_object_semantic_random} reports the exact
Semantic-vs-Random values. The ordering of Random\(R\) and Structured\(R\) is
not the same at every retained fraction. Structured\(R\) stays below
Random\(R\) at every \(R\) for the four scene models, Point-MAE, and PCP-MAE,
but for PointGPT it is above Random\(R\) at \(R=20\) (\(69.83\) vs.\
\(68.03\)) and \(R=10\) (\(67.74\) vs.\ \(55.80\)). The main text compares
the conditions at \(R=50\) and does not claim one ordering for all retained
fractions.

\begin{table}[!htbp]
\centering
\scriptsize
\caption{\textbf{Semantic-vs-random thinning on ShapeNetPart.}
Scores are instance mIoU on unique retained original points. Semantic\(R\)
keeps \(R\%\) of points within each ground-truth part. The table is used to
verify that Semantic\(R\) tracks Random\(R\) closely under the same scoring
rule; it is not used to claim monotonicity across retained fractions.}
\label{tab:app_object_semantic_random}
\setlength{\tabcolsep}{5pt}
\renewcommand{\arraystretch}{1.05}
\begin{tabular}{llrrr}
\toprule
Model & \(R\) & Random\(R\) & Semantic\(R\) & Semantic--Random \\
\midrule
PointGPT  & 80 & 85.54 & 85.33 & -0.21 \\
PointGPT  & 50 & 84.42 & 84.20 & -0.22 \\
PointGPT  & 20 & 68.03 & 67.40 & -0.63 \\
PointGPT  & 10 & 55.80 & 54.95 & -0.85 \\
\midrule
Point-MAE & 80 & 86.14 & 85.97 & -0.17 \\
Point-MAE & 50 & 85.93 & 85.91 & -0.02 \\
Point-MAE & 20 & 82.25 & 81.83 & -0.42 \\
Point-MAE & 10 & 69.13 & 68.86 & -0.27 \\
\midrule
PCP-MAE   & 80 & 86.06 & 85.92 & -0.13 \\
PCP-MAE   & 50 & 85.82 & 85.61 & -0.21 \\
PCP-MAE   & 20 & 82.16 & 81.99 & -0.17 \\
PCP-MAE   & 10 & 68.29 & 67.88 & -0.41 \\
\bottomrule
\end{tabular}
\end{table}

\paragraph{Rotation sensitivity.}
Rotation changes the coordinate frame without removing points, so it asks a
different question from missing-point robustness, and its interpretation depends
on the task. Object orientation may be arbitrary, so robustness to 3D rotations
can be desirable for object-centric data. Indoor scene benchmarks are typically
aligned with gravity, so height and orientation relative to the up-axis are useful
cues. Utonia~\citep{zhang2026utonia} applies full \(\mathrm{SO}(3)\) rotations
to object data while largely preserving the scene up-axis, and
LAM3C~\citep{yamada2026lam3c} reports that \(z\)-axis alignment improves ScanNet
linear probing by \(5.3\) points. We therefore treat rotation sensitivity as a
separate, task-dependent diagnostic and evaluate it on objects
(Table~\ref{tab:app_rotation}). On ScanObjectNN, the three PointGPT settings
fall from about \(89\%\) to about \(40\%\) under \(z\)-axis rotations and about
\(21\%\) under \(\mathrm{SO}(3)\) rotations. On ShapeNetPart, PointGPT falls from
\(85.26\) to \(35.73\) and \(32.68\) instance mIoU, and Point-MAE from \(85.88\)
to \(35.17\) and \(32.53\), so in this comparison the sensitivity is not limited
to PointGPT or to autoregressive pretraining.

\begin{table}[!htbp]
\centering
\scriptsize
\caption{\textbf{Object-level rotation sensitivity.} Clean score and drop from
clean in percentage points, averaged over \(z\)-axis rotations and over random
\(\mathrm{SO}(3)\) rotations. ScanObjectNN \texttt{obj\_bg} reports top-1
accuracy for two training seeds per setting, and ShapeNetPart reports instance mIoU
over \(45^\circ,\dots,315^\circ\) and eight \(\mathrm{SO}(3)\) rotations per
shape. The ShapeNetPart PointGPT clean value differs from Figure~\ref{fig:q2_support_reliance}
because this protocol uses its own frozen sampling, so each row should be read
against its own clean value. Point-MAE uses the official checkpoint.}
\label{tab:app_rotation}
\begin{tabular}{llccc}
\toprule
Dataset & Model / setting & Clean & \(z\)-axis drop & \(\mathrm{SO}(3)\) drop \\
\midrule
ScanObjectNN & PointGPT, mask on (seed 1 / 2) & 91.6 / 89.3 & 48.5 / 48.4 & 68.9 / 69.8 \\
ScanObjectNN & PointGPT, no mask (seed 1 / 2) & 87.4 / 88.3 & 48.2 / 50.6 & 65.4 / 68.8 \\
ScanObjectNN & PointGPT, no mask + random order (seed 1 / 2) & 90.2 / 88.8 & 48.8 / 48.8 & 68.2 / 68.9 \\
\midrule
ShapeNetPart & PointGPT & 85.26 & 49.5 & 52.6 \\
ShapeNetPart & Point-MAE & 85.88 & 50.7 & 53.4 \\
\bottomrule
\end{tabular}
\end{table}

\paragraph{Scope of support tests.}
Structured50 and Semantic50 use single perturbation designs: spatial cells for
structured scene support and per-part thinning for Semantic50. Alternative
structured-removal schemes may yield different sensitivity profiles. The
support tests should be read as controlled stress tests under these
perturbation families, not as exhaustive sensor simulations.

\FloatBarrier

\section{Reported-Score Details}
\label{app:reported_score_details}

\paragraph{Oracle@\(k\).}
Oracle@\(k\) measures candidate-set headroom. The prediction is corrected only
when the ground-truth class is already among the top-\(k\) candidates. It is a
diagnostic, not a prediction method. Elements whose label is
outside the top-\(k\) keep their top-1 prediction, so Oracle@\(k\) is not the
largest mIoU over all ways of choosing among the top-\(k\) candidates.
Oracle@\(k\) is computed against the standard 20-class ScanNet validation
labels, and we do not separately estimate annotation error.

\paragraph{Post-hoc readout checks.}
The main text reports three fixed-representation checks: class-prior
correction, prototype/kNN readout, and constrained top-\(k\) reranking.
Class-prior correction is related to decoupled and balanced classifier
adjustments~\citep{kang2020decoupling,ren2020balanced}; prototype/kNN readout
uses prototype or nearest-neighbor decisions in the feature space
\citep{snell2017prototypical,wu2018instance}. Table~\ref{tab:app_readout_headroom}
reports candidate-set headroom and the best fixed-representation post-hoc
readout value for each row.

\begin{table}[!htbp]
\centering
\scriptsize
\caption{\textbf{Detailed candidate-set headroom and post-hoc readout summary.}
Top-1 is the reported ScanNet mIoU. Oracle@\(k\) reports candidate-set
headroom under the top-\(k\) correction rule. Best post-hoc readout is the
best mIoU among class-prior correction, prototype/kNN readout, and constrained
top-\(k\) reranking, with the representation kept fixed. All values are
percentages.}
\label{tab:app_readout_headroom}
\setlength{\tabcolsep}{5pt}
\renewcommand{\arraystretch}{1.05}
\resizebox{0.78\linewidth}{!}{%
\begin{tabular}{lrrrr}
\toprule
Model
& Top-1 mIoU (\%)
& Oracle@2 mIoU (\%)
& Oracle@5 mIoU (\%)
& Best post-hoc mIoU (\%) \\
\midrule
Concerto decoder      & 77.78 & 91.97 & 97.75 & 77.80 \\
Sonata linear probe   & 70.86 & 87.47 & 96.70 & 71.03 \\
Utonia official & 75.73 & 91.16 & 98.21 & 75.74 \\
PTv3 supervised       & 77.16 & 88.89 & 96.47 & 77.29 \\
\bottomrule
\end{tabular}}
\end{table}

\paragraph{Additional readout and adaptation checks.}
Additional fixed-readout variants of class-prior correction, prototype/kNN
readout, and top-\(k\) reranking were evaluated during the readout check. They
did not materially change the fixed-representation scores beyond the best
post-hoc readout values in Table~\ref{tab:app_readout_headroom}. Separate
adaptation variants that update encoder or decoder parameters were also
tested, but they use different parameter-update budgets and are not used as
direct evidence for the fixed-readout claim.

\paragraph{Readout settings.}
All readouts keep the backbone fixed and are fit on training-scene features.
Class-prior correction covers \(\tau\)-normalization
(\(\tau\in\{0.25,0.5,0.75,1\}\)) and logit adjustment, which rescale the
base-head weights or shift its logits without training, and classifier re-training and balanced
softmax, which retrain a linear classifier initialized from the base head for
2000 steps with batch size 4096 and learning rate \(10^{-3}\) on a bank of up
to 200{,}000 points with a class-balanced sampler.
Prototype and kNN readouts predict from
\((1-\lambda)p_{\mathrm{head}}+\lambda p_{\mathrm{bank}}\) with
\(\lambda\in\{0.05,0.1,0.2,0.4\}\) and, for kNN, \(k\in\{5,10,20,50\}\).
Constrained top-\(k\) reranking fits a candidate-local reranker on training
scenes. Its validation-aware variant is selected on held-out training scenes and
applied once to the ScanNet validation set. These settings describe the Concerto
head, and Sonata, Utonia, and PTv3 use the same families through their own
evaluators. The best post-hoc value is the highest validation mIoU across
variants, so it is an optimistic estimate of what these families recover.

\paragraph{Checkpoint selection.}
For Point-MAE and PCP-MAE, the standard rows evaluate the official fine-tuned
checkpoints. The held-out rows fine-tune from the official pretraining
checkpoint on the remaining \(90\%\) of the training set after reserving a
class-stratified \(10\%\) held-out split, evaluate the held-out split every
epoch, and report the best checkpoint once on the test split. For PointGPT-S,
both rows fine-tune from the official pretraining checkpoint. One selects the
checkpoint on the test split, and the other is a separate run that selects on a
\(10\%\) split held out from the training set. The standard and held-out rows therefore compare
complete fine-tuning and selection protocols rather than checkpoint selection
along one training trajectory, and their differences are not isolated estimates
of test-based selection bias.

\paragraph{Scope of reported-score tests.}
The post-hoc readout checks cover finite readout families: class-prior
correction, prototype/kNN readout, top-\(k\) reranking, and closely related
variants. Larger or different readout and adaptation procedures may yield
different profiles. In the checkpoint-selection comparison, held-out selection gives lower
accuracy in all nine model and split comparisons of
Table~\ref{tab:q3_reporting_protocol}, by \(0.17\) to \(3.96\) points.

\FloatBarrier

\section{Checkpoint, Protocol, and Compute Details}
\label{app:checkpoint_details}

\paragraph{Checkpoint provenance.}
Unless a local diagnostic variant is explicitly marked, we use official
checkpoints for the Concerto, Sonata, Utonia, PTv3, PointGPT, Point-MAE, and
PCP-MAE rows. Concerto pretext-side rows use the official backbone with an
image-target projection head refit for a short schedule when the official checkpoint does not
include the projection head needed for target-swap evaluation. PointGPT relaxed
rows are locally trained no-mask and order-randomized variants and are reported
separately from the official-checkpoint rows. Sonata is used as an
additional SSL model for support and reported-score diagnostics.

\paragraph{Protocol notes.}
The coordinate-only control predicts the same target features from pooled XYZ
coordinates with a two-layer MLP. For PointGPT relaxed rows, we use the public
PointGPT downstream protocols for ScanObjectNN and ShapeNetPart and report
first-to-final pretext-loss decrease to show that the relaxed runs were
optimized.

\paragraph{Sonata.}
Recent work raises data-provenance concerns for scene-level point-cloud SSL
pretraining, including downstream-scene inclusion during pretraining
\citep{yamada2026lam3c}. For the Sonata rows in this paper, the official
Sonata backbone and ScanNet linear head are used as an additional SSL model
under its ScanNet evaluation protocol. These rows are used for support
and reported-score tests, not as pretext-side interventions.

\paragraph{PointGPT grouping and reference rows.}
The \texttt{obj\_bg} value in the main PointGPT mask/order table uses
voxel-center + kNN grouping, for which the reference model gives \(90.36\%\).
The checkpoint-selection table uses the standard
FPS+kNN grouping, where the corresponding standard row is \(90.02\%\). The
relaxed PointGPT rows in the mask/order table and the grouping-control rows
therefore answer different questions and should not be compared as direct
accuracy deltas.

\paragraph{Code availability.}
Our code release contains the evaluation scripts, support-perturbation 
scripts, readout-check scripts, plotting scripts, and local diagnostic 
variants explicitly marked in the paper. The diagnostic code and reproduction
scripts are available at
\url{https://github.com/KohsukeIde/WhatScoresMiss}.

\paragraph{Compute resources.}
The serialization, rotation, target-distance, and corrected PointGPT retention
evaluations were run on ABCI 3.0 and ABCI-Q.
Local diagnostic runs were executed on a workstation equipped with an NVIDIA
RTX PRO 6000 Blackwell Workstation Edition GPU with 96 GB of GDDR7 ECC
memory. Per-experiment runtime and total GPU-hours were not
recorded. The locally trained PointGPT
relaxed variants and Concerto diagnostic controls are the main local training
runs.

\FloatBarrier

\section{Grouping Controls}
\label{app:grouping_controls}

Grouping controls are specific to PointGPT-style object models
\citep{chen2023pointgpt}. The checkpoint and downstream head are fixed while
the grouping operator is changed at evaluation time. The goal is to test
whether the object-level support pattern is driven only by center selection or
by local neighborhood construction.

\begin{table}[!htbp]
\centering
\scriptsize
\caption{\textbf{PointGPT grouping controls.}
All rows keep the trained checkpoint and downstream head fixed while changing
the grouping operator at evaluation time. ScanObjectNN reports
\texttt{obj\_bg} top-1 accuracy; ShapeNetPart reports class-average IoU.
Random grouping destroys local neighborhoods; the other grouping changes
preserve local neighborhoods more closely. All values are percentages.}
\label{tab:app_grouping_controls}
\setlength{\tabcolsep}{3pt}
\renewcommand{\arraystretch}{1.05}
\resizebox{\linewidth}{!}{%
\begin{tabular}{llrrrrr}
\toprule
Task / metric
& Row
& FPS+kNN
& Random center+kNN
& Voxel center+kNN
& Radius+FPS
& Random grouping \\
\midrule
ScanObjectNN top-1
& PointGPT-S official
& 90.02 & 89.50 & 90.36 & 91.39 & 7.57 \\
ScanObjectNN top-1
& PointGPT-S no-mask
& 87.09 & 83.82 & 86.57 & 87.95 & 8.78 \\
ShapeNetPart class-avg IoU
& PointGPT-S official
& 83.35 & 80.49 & 82.57 & 83.14 & 42.61 \\
ShapeNetPart class-avg IoU
& PointGPT-S no-mask
& 82.87 & 80.27 & 81.86 & 83.08 & 44.35 \\
\bottomrule
\end{tabular}}
\end{table}

These controls support an object-level conclusion: PointGPT-style models
depend on local patch neighborhoods, while random point-drop robustness is not
explained by FPS center selection alone. They do not establish a general
architecture-level claim for all point-cloud models.

\end{document}